\documentclass[letterpaper]{article}

\usepackage{aaai2027}
\usepackage{amsmath}
\usepackage{amsthm}
\newtheorem{proposition}{Proposition}
\newtheorem{corollary}{Corollary}[proposition]
\usepackage{amssymb}
\usepackage[hyphens]{url}
\usepackage{graphicx}
\usepackage{booktabs}   
\usepackage{array}      
\usepackage{natbib}
\usepackage{caption}

\graphicspath{{figures/}}

\title{Auditing Recall of Named Entity Recognition Systems via Representative Sentence Sampling}

\author{
    Nischal Subedi\textsuperscript{\rm 1},
    Cencheng Shen\textsuperscript{\rm 2},
    Peng Zhao\textsuperscript{\rm 1}
}
\affiliations{
    \textsuperscript{\rm 1}University of Delaware\\
    \textsuperscript{\rm 2}Microsoft Research
}

\begin{document}

\maketitle

\begin{abstract}
A deployed named entity recognition (NER) system's misses leave no trace in its output, so its recall on a new, unlabeled corpus cannot be measured from predictions alone. We run several heterogeneous NER systems on one corpus and treat their disagreement as capture--recapture data. We show that classical capture--recapture estimators fail in deployment through two errors of opposite sign. False-positive singleton spans inflate the estimate by a closed-form amount, and mentions missed by every system cause an underestimate that we prove no output-only method can correct. Labeling predicted spans removes the first error but not the second, because the second lies in the sampling frame rather than the estimator. We therefore change the frame. Representative sentence auditing annotates a uniform sample of sentences and corrects a system-derived proxy, giving a design-unbiased mention total and a design-consistent pooled recall, both with intervals. Proxy quality affects only interval width, and a 50-sentence pilot decides when output-only estimates suffice. Across 17 settings on eight corpora, 200 audited sentences estimate the mention total within 0.9--5.3\%, where 1,000 labeled clusters err by up to 23.6\%, and recall within 2.9 points with 91--97\% interval coverage.
\end{abstract}

\begin{links}
    \link{Code}{https://github.com/Nischal1011/capture-recapture-ner}
\end{links}

\section{Introduction}
\label{sec_introduction}

Named entity recognition (NER) converts unstructured text into typed mention
spans used in search, database construction, and downstream information
extraction. NER systems are usually evaluated using precision, recall, and
F$_1$ on an annotated sample. These measures support system comparison,
but deployment raises a different question. How many true mentions has a
deployed system missed in a new, unlabeled corpus?

Running several extractors on the same text is common in classifier
combination, service aggregation, biomedical silver-standard construction,
and social-media tool comparison
\cite{florian2003named,rizzo2012nerd,rebholzschuhmann2010calbc,derczynski2015analysis}.
We use multiple extractors for a different purpose. Rather than combining
their outputs, we retain extractor identity and use disagreement to audit
recall on the target corpus.

This audit can be viewed as hidden-population estimation. A true mention is
defined by its sentence, span boundaries, and entity type. If gold mention
units were available, each extractor would indicate whether it captured
each mention under exact span-and-type matching. The resulting vector is
the mention's \emph{capture history}. Our target is \emph{pooled recall},
the fraction of true mentions captured by at least one extractor in the
specified pool; the same estimate of the true mention total also gives each
extractor's own recall. Mentions missed by every extractor have an unobserved
all-zero history. Classical multiple-systems estimators infer this unseen
count from the observed capture histories
\cite{petersen1896yearly,chao1984nonparametric,burnham1978estimation}.
In our oracle analysis, where gold mention units are known, they are
accurate when extractor support, the share of mentions the pool captures,
is high, and degrade when it is weak.

Deployment differs from this oracle setting in two ways. First, a
\emph{structural zero} is a mention with zero capture probability under
every extractor in the specified pool. Such mentions leave no evidence in
the outputs, so their number is not identifiable from those outputs alone.

Second, gold mention units are unavailable, so capture histories must be
constructed from predictions. We reconcile predictions with identical
sentence-level span boundaries and entity type into \emph{predicted mention
clusters}. Each cluster is a candidate mention, and its agreement count is
the number of distinct extractors producing that prediction. False
positives, boundary errors, and type errors inflate the singleton
frequency used by capture--recapture estimators. Agreement filtering and
cluster labels reduce this membership error but cannot recover mentions
outside the predicted-cluster frame.

\begin{figure*}[t]
\centering
\includegraphics[width=\textwidth]{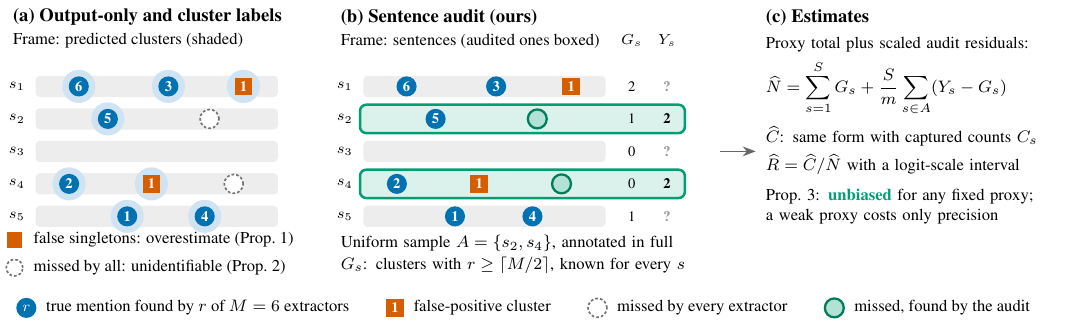}
\caption{Overview. (a)~Output-only estimators and cluster labels see only
predicted clusters. False-positive singletons inflate $f_1$, and mentions
missed by every extractor leave no trace. (b)~Representative sentence
auditing samples sentences uniformly and annotates them exhaustively, so
every mention is reachable. The proxy $G_s$ is known for every sentence,
the true count $Y_s$ only for audited ones. (c)~The proxy total plus scaled
audit residuals gives design-unbiased totals and a design-consistent
pooled recall.}
\label{fig:overview}
\end{figure*}

We address this limitation by changing the sampling frame
(Figure~\ref{fig:overview}). We sample
sentences with equal probability and annotate each selected sentence
exhaustively, making every corpus mention reachable through its sentence.
A fixed sentence-level proxy is constructed from half-supported predicted
clusters, those found by at least $\lceil M/2\rceil$ extractors, before sampling. Combining its corpus-wide total with
residuals observed in the audited sentences yields finite-population
difference estimators for the total number of true mentions and the number
captured by the extractor pool. These totals are design-unbiased, and their
ratio is a design-consistent estimator of pooled recall with design-based
intervals. The proxy improves precision through model-assisted survey
sampling and prediction-powered inference
\cite{sarndal1992model,angelopoulos2023prediction}, while probability
sampling provides design-based validity.

Our study makes three contributions.
\begin{itemize}
    \item It separates two failures of output-only estimation. False
    singleton clusters cause overestimation, while mentions outside every
    extractor output cause underestimation.

    \item It formalizes these failures through a singleton-contamination
    result and a non-identifiability bound for structural-zero mentions,
    supported by a controlled simulation.

    \item It introduces representative sentence auditing for design-based
    estimation of the mention total and pooled recall, with a pilot test
    that decides when output-only estimation can be trusted, and evaluates
    it on 17 settings across newswire, biomedical, social-media, and five
    cross-domain corpora.
\end{itemize}

With 200 annotated sentences, representative auditing reduces mean absolute
error by a factor of three to five relative to unassisted random sampling
where the proxy is informative. On WNUT-17 and five low-coverage CrossNER pools,
200 sentences give 1.3--5.3\% error where 1,000 cluster labels give up to
23.6\%. In all 17 settings, recall estimates fall within 2.9 points of the
truth and 95\% intervals cover it in 91--97\% of draws. The results show that the sampling frame, rather
than the choice among output-only estimators, is the central constraint on
corpus-level recall estimation.

\section{Related Work}
\label{sec_related_work}
NER benchmarks report precision, recall, and F$_1$
on annotated samples
\cite{tjongkimsang2003conll,li2016bc5cdr,derczynski2017results}, and running
multiple recognizers is common in classifier combination, aggregation,
silver-standard construction, pre-annotation, and cross-domain comparison
\cite{florian2003named,rizzo2012nerd,rebholzschuhmann2010calbc,
derczynski2015analysis,lu2016evaluating,verma2023comparing,
jiang2016evaluating,fu2021spanner}. We use their disagreement to audit
coverage instead.

Agreement-based performance estimation similarly infers accuracy from
unlabeled inputs \cite{platanios2014estimating,chen2021detecting}, but these
methods assume a fixed, fully observed evaluation population and estimate
which of its predictions are correct. For NER recall, a mention absent from
every output never enters that population, so the error to correct is in
coverage, which relabeling predictions cannot fix.

Capture--recapture estimates hidden population size from overlapping lists
\cite{petersen1896yearly,chapman1951some,chao1984nonparametric,
chao1987estimating,burnham1978estimation,otis1978statistical,
fienberg1972multiple,bishop1975discrete,cormack1989loglinear}, with known
sensitivity to list dependence and sparse captures
\cite{hook1995capture,bird2018multiple}, and record-linkage errors can bias
coverage estimates \cite{dasylva2024models}. NER adds membership error, since
predicted spans must be clustered and many singleton clusters are spurious,
while true all-zero mentions have no cluster to label.
Capture--recapture has also estimated knowledge-graph class completeness
from crowd-edited lists \cite{luggen2019nonparametric}, which presumes that
every capture is real and every unit capturable, the two assumptions that
extraction violates. Related
incomplete-evaluation settings, including IR pooling, test-collection
construction, search-engine coverage comparison, and open-world
knowledge-base completeness
\cite{zobel1998reliable,cormack1998efficient,voorhees2002philosophy,
buckley2004retrieval,bharat1998technique,razniewski2024completeness},
estimate documents, relevance, coverage, or facts rather than span-level
mentions in a fixed corpus. E-discovery recall estimation samples the whole
document collection \cite{webber2013approximate}; there the target units are
listed, whereas mentions are not, so we sample the sentences that contain
them.

Agreement also supports latent-label estimation, active learning, and weak
supervision \cite{dawid1979maximum,seung1992query,settles2009active,
lakshminarayanan2017simple,ratner2017snorkel}. These methods likewise operate
over a fixed set of instances and estimate labels or select instances within
it; they do not address whether the instance set itself is complete. Our
sentence audit is a finite-population difference or prediction-powered
estimator using extractor-derived counts as an auxiliary proxy
\cite{sarndal1992model,angelopoulos2023prediction,angelopoulos2023ppiplus}.
Stratified and active variants allocate labels using proxy-defined strata or
model uncertainty \cite{fisch2024stratified,zrnic2024active}, and we use the
stratified form within the sentence frame. Like PPI, they assume the target
units are listed, which recall's denominator violates. The key distinction is the sampling frame. These literatures refine
confidence about units already exposed to the auditor, whereas
representative sentence sampling changes which units are exposed.

\section{Statistical Framework}
\label{sec:framework}

\subsection{Estimand and Capture Histories}
\label{sec:target}
\label{sec:capture_recapture}

Let $\mathcal{T}$ be the set of true mentions in a fixed corpus and $\mathcal{U}$ the reconciled union produced by $M$ extractors. Our target is pooled recall, which depends on the population total $N=|\mathcal{T}|$ and the captured count $C=|\mathcal{T}\cap\mathcal{U}|$ through
$$ R_{\mathrm{pool}} = \frac{|\mathcal{T}\cap\mathcal{U}|}{N} = \frac{C}{N}. $$
Both $N$ and $C$ concern true mentions and are unobserved in deployment. The predicted union is not $C$, because predicted spans include false positives, boundary errors, and type errors. Estimating recall therefore requires estimating both a numerator and a denominator, not $N$ alone.

For each true mention $i$ and extractor $m$, let $X_{im}\in\{0,1\}$ indicate exact span-and-type capture. Define
$$ f_j = \sum_{i=1}^{N} \mathbf{1} \left[ \sum_{m=1}^{M}X_{im}=j \right], \qquad n=\sum_{j=1}^{M}f_j. $$
Here, $f_j$ counts mentions captured by exactly $j$ extractors and $n$ is the number captured at least once. The all-zero count $f_0$ is unobserved without complete annotation, and $N=n+f_0$.

We pre-specify the second-order incidence jackknife \cite{burnham1978estimation}
\begin{equation}
\widehat N_{\mathrm{J2}} = n + \frac{2M-3}{M}f_1 - \frac{(M-2)^2}{M(M-1)}f_2.
\label{eq:jackknife2}
\end{equation}
Jackknife2 extrapolates from singleton and doubleton frequencies. We apply it without dataset-specific tuning to pools containing at least five extractors. Its accuracy depends on whether the observed frequency distribution supports extrapolation beyond the observed union.

The realized capture matrix is fixed for a given corpus and extractor pool. Capture probabilities refer to a superpopulation (the true underlying data distribution) over mentions or comparable corpus realizations. A structural zero has zero capture probability under every extractor in the specified pool. A mention missed by every evaluated extractor in the realized corpus need
not be structural.

\subsection{Dependence and Structural Misses}
\label{sec:dependence}
\label{sec:structural_zeros}

Output-only estimation is fragile to inter-extractor dependence. For two
extractors with marginal capture probabilities $p_1,p_2$ and joint probability
$p_{12}$, the Petersen estimator satisfies
$\widehat N_{12}/N \xrightarrow{p} 1/L_{12}$, where the population lift
$L_{12}=p_{12}/(p_1p_2)$ measures joint capture relative to marginal coverage;
positively dependent extractors ($L_{12}\ge 1$) yield asymptotic
underestimation. For a fixed capture table, $\widehat N_{12}/N = 1/L_{12}$ holds
exactly, so population lift is a reparameterization of pairwise Petersen bias
rather than an independent predictor of it; it also requires the gold total and
therefore explains pairwise bias without correcting it. We state this formally,
and characterize higher-order pairwise dependence across the pools, in the
supplement (Proposition S1).

A second and more consequential fragility is specific to predicted output. In deployment $f_1$ is contaminated by false-positive singleton clusters, and Jackknife2 is highly sensitive to that contamination.

\begin{proposition}[Jackknife sensitivity to false singletons]
\label{prop:singleton}
Suppose $q$ spurious single-system clusters are added to the observed frequencies, so that $n\mapsto n+q$, $f_1\mapsto f_1+q$, and $f_2$ is unchanged. Then the second-order jackknife estimate changes by
$$ \Delta\widehat N_{\mathrm{J2}} = q\left(1+\frac{2M-3}{M}\right) = \frac{3(M-1)}{M}\,q. $$
\end{proposition}

The result follows by substituting the increments into \eqref{eq:jackknife2}. At $M=6$, each spurious singleton adds $2.5$ to the estimate. The $5{,}637$ excess singleton clusters on CoNLL-2003 therefore contribute an artificial mass of roughly $14{,}100$, explaining why raw-cluster Jackknife2 overshoots by more than one hundred percent. The slope $3(M-1)/M$ increases in $M$, so each false singleton costs more in a larger pool, and an added extractor that contributes mostly spurious singletons can worsen the estimate.

Dependence and singleton contamination are not the only limitations of output-only estimation. Partition the population into $N_R$ reachable mentions and $N_0$ structural zeros, where $N=N_R+N_0$ and $\rho=N_0/N$. Reachable mentions have positive capture probability under at least one extractor. Structural zeros never produce an observed capture history.

\begin{proposition}[Non-identifiability of structural missed mass]
\label{prop:nonidentifiability}
Consider a deterministic or randomized procedure that observes only the nonzero capture histories. Populations with the same reachable mentions but different structural-zero populations induce the same distribution over those histories. The full population total is therefore not identifiable from extractor outputs alone.

If the larger population has structural fraction $\rho$, every such procedure has worst-case absolute relative error at least $\rho/(2-\rho)$ over the two observationally equivalent populations.
\end{proposition}

To obtain the bound, compare the indistinguishable totals $N^{(1)}=N_R$ and $N^{(2)}=N_R/(1-\rho)$. Adding structural zeros to $N^{(1)}$ leaves every nonzero capture history unchanged, so any output-only procedure must return the same estimate under both populations. Equalizing its relative errors for the two totals gives the stated minimax error. The full argument is provided in the supplement (Proposition S2).

The proposition does not imply that every mention missed by all evaluated
extractors is structural. Dependence, capture heterogeneity, model misspecification, and finite-sample variation can also produce all-zero histories. It establishes that extractor outputs alone cannot certify completeness outside the support of the extractor design.

\subsection{Predicted Clusters and Sentence Auditing}
\label{sec:predicted_clusters}
\label{sec:sentence_auditing}

Gold mention units are unavailable in deployment. We therefore reconcile identical predicted spans and types into clusters $\mathcal{C}$. Each cluster $c$ has an agreement count $r_c\in\{1,\ldots,M\}$ and an unknown truth indicator $Y_c\in\{0,1\}$.

Predicted clusters contain false positives, boundary errors, and type errors. False-positive singletons are especially consequential because they inflate $f_1$, as quantified in Proposition~\ref{prop:singleton}. With labeled clusters, agreement-stratum frequencies can be adjusted using
$$ \widehat f_j = |\mathcal{C}_j|\widehat\pi_j, \qquad \widehat\pi_j \approx \Pr(Y_c=1\mid r_c=j). $$
This adjustment corrects membership error among observed clusters but cannot recover mentions that produce no predicted cluster.

Representative sentence auditing uses the corpus itself as the sampling frame. Let $Y_s$ be the true mention count in sentence $s$ and let $G_s$ be a fixed extractor-derived proxy constructed before auditing. For a simple random sample $A$ of $m$ sentences from a corpus of $S$ sentences, define
\begin{equation}
\widehat N_{\mathrm{PPI}} = \sum_{s=1}^{S}G_s + \frac{S}{m} \sum_{s\in A}(Y_s-G_s).
\label{eq:ppi}
\end{equation}
This finite-population difference estimator is an instance of prediction-powered inference \cite{sarndal1992model,angelopoulos2023prediction}. In our experiments $G_s$ counts the half-supported predicted clusters in sentence $s$, those found by at least $\lceil M/2\rceil$ extractors (Figure~\ref{fig:overview}b).

\begin{proposition}[Unbiased sentence residual correction]
\label{prop:ppi}
Under simple random sampling without replacement, $\mathbb{E}[\widehat N_{\mathrm{PPI}}] = N$. Let $R_s=Y_s-G_s$ and $S_R^2 = \frac{1}{S-1} \sum_{s=1}^{S}(R_s-\overline R)^2$. Then
$$ \operatorname{Var}\left(\widehat N_{\mathrm{PPI}}\right) = \frac{S^2}{m} \left(1-\frac{m}{S}\right) S_R^2. $$
\end{proposition}

The result follows because the sampled residual mean is unbiased for the finite-population residual mean. The proxy need not be calibrated for unbiasedness. Its quality affects precision through $S_R^2$. Sentence sampling also retains access to mentions missed by every extractor. The complete derivation appears in the supplement (Proposition S3). The argument holds within strata, so stratifying sentences by extractor signals and sampling every stratum at a known nonzero rate keeps the estimator unbiased; this is stratified PPI \cite{fisch2024stratified}. Sampling only flagged sentences, such as those where extractors disagree, instead leaves the residual elsewhere unobserved.

The same audit estimates recall, because the numerator is available on the sampled sentences at no additional labeling cost. Let $C_s$ be the number of true mentions in sentence $s$ captured by the pool, obtained by matching cached predictions against the exhaustive annotation of the sample, and let $G_s^{C}$ be a fixed proxy for it. Define
\begin{equation}
\widehat C = \sum_{s=1}^{S}G_s^{C} + \frac{S}{m}\sum_{s\in A}(C_s-G_s^{C}), \qquad \widehat R = \frac{\widehat C}{\widehat N}.
\label{eq:recall}
\end{equation}
Because $C_s$ counts captures against audited gold rather than predicted clusters, $\widehat C$ is immune to the false-positive contamination that corrupts the predicted union. Each of $\widehat N$ and $\widehat C$ is design-unbiased by Proposition~\ref{prop:ppi}, so $\widehat R$ is design-consistent, though not exactly unbiased as a ratio.

\begin{proposition}[Variance of the recall estimator]
\label{prop:recall}
Let $R=C/N$ and define the finite-population linearized residual

\[
E_s = (C_s-G_s^{C}) - R(Y_s-G_s).
\]
Let $S_E^2$ denote its finite-population variance. A first-order
linearization gives

\[
\operatorname{Var}\left(\widehat R\right)
\approx
\frac{1}{N^{2}}
\frac{S^2}{m}
\left(1-\frac{m}{S}\right)
S_E^2.
\]
A design-based variance estimate replaces $R$, $N$, and $S_E^2$ with
$\widehat R$, $\widehat N$, and the sample variance of the corresponding
estimated linearized residuals.
\end{proposition}

Intervals for $\widehat R$ are formed on the logit scale and mapped back to
the unit interval, which improves empirical coverage when recall is near
one. The same audit also yields recall estimates for individual extractors
by replacing $C_s$ with the corresponding extractor-specific captured
count $C_s^{(\ell)}$ in the numerator estimator, at no extra annotation
cost. The derivation and coverage results appear in the
supplement as Proposition~S4.

\subsection{Singleton Saturation}
\label{sec:saturation}

We summarize observable support using
\begin{equation}
\widehat{\mathcal S} = 1-\frac{f_1}{n}.
\label{eq:saturation}
\end{equation}
Higher values indicate that a larger proportion of observed units is supported by multiple extractors. The statistic is related to sample-coverage measures \cite{efron1976estimating,chao2012coverage}, although $n$ counts distinct observed units rather than capture incidences.

Singleton saturation needs no gold labels but is neither an estimate of recall nor a calibrated decision rule, since structural missed mass does not affect it and false-positive singletons distort it. We use it only as a warning that output-only extrapolation may be unreliable.

\section{Experimental Design}
\label{sec:methods}

We evaluate in three stages. Oracle gold capture histories isolate
population-size estimation from false positives and clustering error,
predicted clusters measure deployment-time error, and limited cluster and
sentence labels compare practical corrections.

\subsection{Datasets and Settings}

We use CoNLL-2003 newswire \cite{tjongkimsang2003conll}, BC5CDR biomedical text
\cite{li2016bc5cdr}, and WNUT-17 social media
\cite{derczynski2017results}. These corpora span high-support and low-support
extractor regimes. Because WNUT-17 is the only low-support benchmark among
them, we add the five CrossNER domains (AI, literature, music, politics,
science) \cite{liu2021crossner}. The six non-LLM extractor families are
trained either on each domain's full training split (100--200 sentences) or
on its first 50 sentences, which lowers pooled recall from 0.79--0.89 to
0.63--0.78, the WNUT-17 level, and are run on the test split.
Table~\ref{tab:settings} summarizes the evaluation settings.

CoNLL-2003 and BC5CDR use full-corpus six-system pools and 500-sentence
seven-system subsets containing the LLM. WNUT-17 additionally uses the LLM over
the full test set, allowing us to test whether increased coverage resolves the
low-support regime. We also re-run CoNLL-2003 on the corrected CoNLL++ labels
\cite{wang2019crossweigh} as a label-quality check.

\begin{table}[t]
\centering
\footnotesize
\begin{tabular}{@{}lrrcc@{}}
\toprule
\textbf{Setting} & \textbf{Sent.} & $N$ & $M$ & \textbf{Domain} \\
\midrule
CoNLL full        & 3,453 & 5,648 & 6 & News \\
CoNLL 500+LLM     & 500   & 983   & 7 & News \\
BC5CDR full       & 4,798 & 9,809 & 6 & Biomed \\
BC5CDR 500+LLM    & 500   & 1,007 & 7 & Biomed \\
WNUT full         & 1,287 & 1,079 & 6 & Social \\
WNUT 500+LLM      & 500   & 429   & 7 & Social \\
WNUT full+LLM     & 1,287 & 1,079 & 7 & Social \\
CrossNER ($\times$10) & 416--651 & 1,809--4,209 & 6 & Mixed \\
\bottomrule
\end{tabular}
\caption{Evaluation settings. $N$ denotes gold mentions and $M$ denotes
extractors. The 500+LLM rows are 500-sentence subsets on which the prompted
extractor is added. CrossNER contributes five domains, each with a
full-data and a 50-sentence training pool.}
\label{tab:settings}
\end{table}

\subsection{Extractor Pool}

The heterogeneous pool contains a train-set gazetteer, a feature-based CRF
\cite{lafferty2001conditional}, spaCy or scispaCy
\cite{neumann2019scispacy}, BERT \cite{devlin2019bert}, BERT-CRF, a
domain-specific RoBERTa or BioBERT tagger
\cite{liu2019roberta,lee2020biobert}, and GPT-4o-mini
\cite{openai2024gpt4omini}. The pool mixes lexical, statistical, neural,
domain-specific, and prompted extractors. We retain weaker systems deliberately,
since distinct captures are informative about the unseen tail even when a
system's own accuracy is low.

Union coverage is high on CoNLL-2003 and BC5CDR but reaches only 657 of 1,079
WNUT-17 mentions, rising to 776 with GPT-4o-mini as the seventh system (WNUT full+LLM)
and to 820 when GPT-4o is added as an eighth system in an ablation. Thus a
stronger LLM does not resolve the low-support regime. These are realized
coverage levels under the evaluated pools, not estimates of structural-zero
mass. Transformer checkpoints are bert-base-cased and roberta-base on CoNLL-2003
and CrossNER, PubMedBERT and BioBERT v1.1 on BC5CDR, and roberta-base and
bert-base-cased on WNUT-17; the first also backs BERT-CRF. spaCy uses
en\_core\_web\_sm, replaced by scispaCy en\_ner\_bc5cdr\_md on BC5CDR.
Transformers use seed 42 and LLMs temperature 0. Per-extractor coverage and
additional system details appear in the supplement.

\subsection{Capture Histories and Predicted Clusters}

In the oracle diagnostic, which is not deployable, each gold mention receives a binary history indicating
which systems capture it under exact span-and-type matching. Gold defines the
units and supplies the true total only for evaluation. The estimators receive
only the nonzero capture frequencies.

Practical estimation instead operates on predicted spans. Represent a prediction
as $\hat e=(s,a,b,t,m)$, where $s$ is the sentence, $a$ and $b$ are token
offsets, $t$ is the entity type, and $m$ is the extractor. For predictions in
the same sentence and type, define

\[
J(\hat e,\hat e')
=
\frac{|[a,b]\cap[a',b']|}
{|[a,b]\cup[a',b']|}.
\]
We connect two predictions when $J(\hat e,\hat e')\geq\tau$ and use connected
components as clusters. The agreement count is the number of distinct
extractors represented in a component. Main experiments use exact span
clustering with $\tau=1$, so two systems that bracket a mention differently
contribute two singletons rather than one doubleton.

\subsection{Estimators and Baselines}

\paragraph{Gold-matrix estimators.}
We compare the observed union, Chao and bias-corrected Chao estimators
\cite{chao1984nonparametric,chao1987estimating}, Jackknife1, Jackknife2
\cite{burnham1978estimation}, and log-linear multiple-systems estimation
\cite{cormack1989loglinear}. Jackknife2
is pre-specified as the primary nonparametric estimator because it uses
singleton and doubleton frequencies and targets heterogeneous reachable
captures under model $M_h$ \cite{otis1978statistical}.

\paragraph{Zero-label cluster baselines.}
We count predicted clusters supported by at least $k$ systems for
$k=1,\ldots,M$. The full sweep measures threshold sensitivity. Its
gold-selected best value is an oracle sensitivity diagnostic, since a low
population-count error can arise when false positives and false negatives
cancel. The deployable baseline uses the pre-specified half-support rule

\[
k=\left\lceil\frac{M}{2}\right\rceil.
\]

\paragraph{Few-label cluster adjustment.}
We sample predicted clusters, estimate truth probability within each agreement
stratum, construct adjusted capture frequencies, and apply capture--recapture.

\paragraph{Few-label sentence auditing.}
We evaluate unassisted random sentence sampling and prediction-powered residual
correction \cite{angelopoulos2023prediction}. The residual estimator uses the
number of half-support clusters in each sentence as its fixed proxy
$G_s$, constructed before the sample is drawn, which preserves design-based
unbiasedness. The text calls this estimator the audit and tables call it
PPI. We also
evaluate the power-tuned PPI++ variant
\cite{angelopoulos2023ppiplus} with
$\widehat{\lambda}^{\star}
=\widehat{\operatorname{Cov}}(Y,G)/\widehat{\operatorname{Var}}(G)$.
The estimator is design-unbiased for any fixed $\lambda$ and recovers the
default at $\lambda=1$; $\widehat{\lambda}^{\star}$ is reported as a
variance-tuned variant. We also compare a stratified design, a disagreement-targeted
design, and a 50-sentence pilot test, defined with their results.

\paragraph{Recall estimation.}
On the same audited sentences we estimate pooled recall. For each sampled
sentence we recover $C_s$, the number of true mentions captured by at least one
extractor, by matching cached predictions against the exhaustive annotation. We
estimate $N$ from true mention counts and $C=\sum_s C_s$ from captured counts
using the same residual form. In all experiments we set $G_s^C=G_s$, the
half-support cluster count. We then form
$\widehat R=\widehat C/\widehat N$ as in \eqref{eq:recall}. The numerator
therefore reuses labels already collected for $\widehat N$ and never assumes
the captured count known.

\subsection{Metrics and Diagnostics}

We measure absolute relative error

\[
\operatorname{ARE}(\widehat N)
=
\frac{|\widehat N-N|}{N}.
\]
Because the error mechanisms have opposite signs, we also report signed
relative bias. Gold-matrix estimator uncertainty is summarized with 2,000
sentence-block bootstrap resamples. Deterministic predicted-cluster baselines
are reported as point estimates. Randomized label-budget methods report mean
absolute relative error over 1,000 label-sample draws, with 95\% Monte Carlo
confidence intervals for that mean. These intervals quantify Monte Carlo
precision and are not confidence intervals for the unknown population total.

For the residual estimators we separately form design-based intervals from the
sampled residual variance in Proposition~\ref{prop:ppi}, report empirical
coverage for the true total and true pooled recall, and use a logit-scale
interval for $\widehat R$ so that endpoints respect the unit interval. Rows
annotating an entire 500-sentence subset are excluded from low-label
comparisons.

We also ablate pool size and composition, sweep agreement thresholds, and
report oracle population lift per extractor pair and singleton saturation
$\widehat{\mathcal S}$ as diagnostics. Full estimator sweeps, dependence
heatmaps, uncertainty results, code, and capture tables appear in the
supplement.

\section{Results and Discussion}
\label{sec:results}

\subsection{Output-Only Estimation Needs High Support}
\label{sec:gold_results}
\label{sec_struct_zero_sim}

\begin{table}[t]
\centering
\footnotesize
\begin{tabular}{@{}lrrrrr@{}}
\toprule
& & & & \multicolumn{2}{c}{Error (\%)} \\
\cmidrule(l){5-6}
Setting & $N$ & $n$ & $n/N$ & Union & J2 \\
\midrule
CoNLL full        & 5,648 & 5,477 & .970 & 3.03  & 0.11 \\
CoNLL 500+LLM     &   983 &   974 & .991 & 0.92  & 0.21 \\
BC5CDR full       & 9,809 & 9,480 & .966 & 3.35  & 1.26 \\
BC5CDR 500+LLM    & 1,007 &   980 & .973 & 2.68  & 1.05 \\
WNUT full         & 1,079 &   657 & .609 & 39.11 & 23.48 \\
WNUT 500+LLM      &   429 &   316 & .737 & 26.34 & 9.41 \\
WNUT full+LLM     & 1,079 &   776 & .719 & 28.08 & 7.13 \\
\bottomrule
\end{tabular}
\caption{Oracle gold-matrix results. $N$ is the true population and
$n$ is the number of mentions detected by at least one extractor.
$n/N$ is pooled recall. Errors are absolute relative errors of the
observed union and Jackknife2. The 500+LLM rows are LLM-included
subsets rather than full-corpus LLM ablations.}
\label{tab:gold_results}
\end{table}

We first isolate the non-identifiability mechanism of
Proposition~\ref{prop:nonidentifiability} in simulation with $N=5{,}000$
mentions, $M=6$ extractors, and 500 replications, making a fraction $\rho$ of
the population structural zeros and drawing the rest from high-,
medium-, and low-capture regimes (full specification in the supplement).

\begin{figure}[t]
    \centering
    \includegraphics[width=\columnwidth]{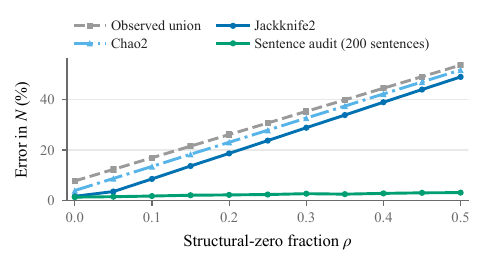}
    \caption{Population estimation as the structural-zero fraction
    increases. Output-only estimators increasingly underestimate the
    total, while the sentence audit with 200 sentences retains low
    error. Results average 500 replications.}
    \label{fig:structural_zero_stress}
\end{figure}

Figure~\ref{fig:structural_zero_stress} shows Jackknife2 error rising to
49.1\% at $\rho=0.50$ while every output-only estimator degrades together,
whereas the audit stays below 3.1\% because its frame
extends beyond extractor outputs. The separation is a property of the
frame, not the estimator; the simulation does not estimate a structural
fraction for any real corpus.

Real corpora show the same split even in the favorable oracle case
(Table~\ref{tab:gold_results}), where gold defines the mention units,
each estimator receives only the nonzero frequencies, and false positives
and clustering error are absent. Jackknife2 is accurate where support is high. On full CoNLL-2003 it cuts
population-total error from 3.03\% (observed union) to 0.11\%, on full
BC5CDR from 3.35\% to 1.26\%, with the LLM subsets at 0.21\% and 1.05\%.
On low-support WNUT-17, Jackknife2 retains 23.48\% error, and
adding GPT-4o-mini lowers it only to 7.13\% with 303 mentions still missed by every extractor. This residual may reflect unsupported mass, dependence,
heterogeneity, and finite-sample variation. WNUT-17 is not an isolated
case, since the simulation and the CrossNER pools trained on 50 sentences
reproduce this regime.

Benchmark label errors do not drive these results. We re-run CoNLL-2003
on the corrected CoNLL++ labels \cite{wang2019crossweigh}, which remove
142 mentions and add 196 ($+54$, $+1.0\%$), and every conclusion holds.
Jackknife2 error moves from 0.11\% to 0.07\%, saturation from 0.972 to
0.974, pooled recall from 0.970 to 0.973. CoNLL++ also validates 534 predicted spans that the original benchmark scored as false positives, so some apparent extractor errors are benchmark omissions.

\begin{table*}[!t]
\centering
\small
\begin{tabular}{lrccrrrrcc}
\toprule
& \multicolumn{7}{c}{Population total $N$} & \multicolumn{2}{c}{Recall @200} \\
\cmidrule(lr){2-8}\cmidrule(lr){9-10}
Setting
& Raw J2
& Half-support
& Best $k$
& C-J2@1k
& PPI@200
& PPI@500
& Rand.@200
& Err (pp) & Cov95 \\
\midrule
CoNLL
& 258.9 & 1.65 ($k=3$) & 1.65 ($k=3$) & 1.61 & 1.14 & 0.68 & 5.48 & 0.81 & .960 \\
BC5CDR
& 106.9 & 0.59 ($k=3$) & 0.59 ($k=3$) & 1.80 & 1.43 & 0.83 & 4.51 & 0.74 & .960 \\
WNUT
& 360.2 & 59.31 ($k=3$) & 33.18 ($k=2$) & 23.56 & 5.06 & 2.83 & 6.25 & 2.87 & .959 \\
WNUT+LLM
& 540.3 & 65.89 ($k=4$) & 11.86 ($k=2$) & 7.62 & 5.28 & 3.02 & 6.25 & 2.87 & .947 \\
\bottomrule
\end{tabular}
\caption{Practical absolute relative error in percent on the four
full-corpus settings. Raw J2 applies Jackknife2 to unlabeled predicted
clusters. Randomized methods report mean error over 1,000
draws. C-J2@1k uses 1,000 labeled clusters. PPI and Rand.\ (unassisted
random sampling) use labeled sentences. Best $k$ uses the gold total and serves as an oracle
sensitivity diagnostic. Rand.@200 is identical for the two WNUT rows
because unassisted sentence sampling does not use the extractor pool.
Recall columns give the mean absolute error of $\widehat R$ in percentage
points and the coverage of its logit-scale 95\% interval with 200 sentences.
Results for three LLM subsets are provided in the supplement.}
\label{tab:practical}
\end{table*}

\subsection{What Drives Output-Only Error}
\label{sec:diagnostic_results}

The pairwise results confirm the dependence-bias characterization. On
BC5CDR, the CRF and gazetteer pair has population lift 1.24 and a
Petersen underestimate of 19.5\%, and larger lift means larger
underestimation across pairs (supplement). Marginal correlation is not a
substitute, since the more correlated BERT and BERT-CRF pair biases
less.

Adding an extractor need not help. On WNUT-17, adding GPT-4o as an eighth system moves
Jackknife2 error from 7.13\% to 8.22\% despite higher coverage, because
the two LLMs overlap heavily. Larger pools
help on CoNLL-2003 and BC5CDR but not on WNUT-17 (supplement), so
complementary captures matter more than pool size.

Across 183 oracle subsets with $M\geq3$, singleton saturation
$\widehat{\mathcal S}=1-f_1/n$ tracks Jackknife2 error (Spearman
$\rho_s=-0.57$; supplement). The CoNLL-2003 and BC5CDR pools
sit at $\widehat{\mathcal S}\approx0.97$ with errors below 1.3\%, WNUT-17
at $\widehat{\mathcal S}\approx0.75$ with 7.13\%. The association is
descriptive, since these configurations share extractors and structural
mass leaves no singleton to count.

\subsection{Cluster Labels Cannot Reach Missed Mentions}
\label{sec:cluster_results}

In deployment, applying Jackknife2 to predicted clusters fails because false-positive singletons dominate the low-frequency tail. Each adds $3(M-1)/M$ to the estimate (Proposition~\ref{prop:singleton}), driving raw-cluster error to 107--540\% (Table~\ref{tab:practical}). This overestimation is the inverse of the structural-miss problem, so a practical estimator must handle both.

A label-free response retains clusters supported by at least $k$
systems. Table~\ref{tab:practical} compares the half-support rule
$k=\lceil M/2\rceil$, the gold-selected best threshold, cluster-adjusted
Jackknife2, and sentence estimators. The half-support rule attains 1.65\%
and 0.59\% on CoNLL-2003 and BC5CDR, but this does not make half
support optimal, nor does population-count error measure the retained
set, since offsetting false positives and negatives can cancel. We
therefore treat agreement filtering as a population-total baseline, not
a method for producing an annotated corpus. On WNUT-17 it removes
genuine low-support mentions, giving 59.31\% and 65.89\% error with a
shifting oracle-best threshold ($k=2$), so a fixed threshold does not
transfer across support regimes.

Cluster-adjusted Jackknife2 with 1,000 labeled clusters errs 1.61\%, 1.80\%, 23.56\%, and 7.62\%. It improves greatly on raw clusters, but on WNUT-17 its error stays an order of magnitude above the high-support settings, because cluster labels cannot reveal mentions outside the prediction universe. This is a frame limitation, not a variance issue, and it does not depend on the proxy. In both WNUT settings, unassisted random sampling of 200 sentences (6.25\%) beats 1,000 labeled clusters (23.56\% and 7.62\%). The ordering reverses on CoNLL-2003 and BC5CDR, where the cluster frame covers nearly every true mention.

\subsection{Sentence Audits Reach Every Mention}
\label{sec:sentence_results}
Under high support, zero-label agreement filtering is already competitive. Under weak support, sentence labels still reach mentions outside the prediction universe, which cluster labels cannot do at any budget, so the audit's advantage comes from the frame.

\begin{figure}[t]
\centering
\includegraphics[width=\columnwidth]{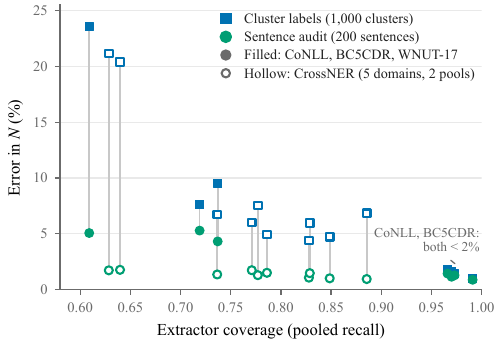}
\caption{Error in the mention total against extractor coverage for all
17 settings. Each segment joins cluster-adjusted Jackknife2 with 1,000
labeled clusters and the 200-sentence audit on the same pool.}
\label{fig:frame_effect}
\end{figure}

\paragraph{Recall inference.} The same 200 sentences estimate pooled recall
without an oracle numerator. Recall error is 0.7--2.9 points on the four
full-corpus settings (Table~\ref{tab:practical}) and 0.3--2.9 points over
all 17 settings, which add the three LLM subsets and ten CrossNER pools
(supplement). Logit-scale 95\% intervals cover
the true recall in 91--97\% of draws.

\paragraph{Low coverage beyond WNUT-17.} Figure~\ref{fig:frame_effect}
places all 17 settings on one coverage axis. Cluster-label error grows as
coverage falls, while audit error stays at 0.9--5.3\%. The CrossNER pools
(hollow markers) show this within the same corpora. With 50 training
sentences instead of the full split, cluster-adjusted Jackknife2 degrades
from 4.4--6.8\% to 6.0--21.2\% error and the half-support rule from
11--31\% to 28--40\%, while the audit moves only from 0.9--1.5\% to
1.3--1.8\%. The two leftmost hollow pools, AI and science, mirror WNUT-17,
with cluster labels at 20--21\% and the audit under 2\%. These test sets
are small, so 200 sentences are 31--48\% of each corpus, but 100 sentences
(15--24\%) already give 2.1--3.0\%.

\paragraph{Budget and design.} Error falls steadily with the budget, from
2.2\% at 50 sentences to 0.7\% at 500 on CoNLL-2003 and from 11.3\% to
2.8\% on WNUT-17 (supplement); high support needs about 100 sentences,
weak support about 500. Auditing only sentences where extractors disagree
is biased, since unflagged sentences also hold missed mentions. On WNUT-17
it underestimates the total by 5.8\%, with 72\% interval coverage. Stratifying by extractor
signals (no prediction, disagreement only, half-supported) and sampling
every stratum at a known nonzero rate keeps coverage at 0.93--0.95 and
cuts error on the three WNUT-17 pools by 7--16\%, since disagreement-only
sentences hold 57--74\% of the residual variance there. Under high support
the gain is small. A poor proxy cannot bias the audit but can cost
accuracy. Using all clusters, mostly false positives, as the proxy on
WNUT+LLM makes plain PPI err 12.5\% against 6.4\% for random sampling,
while power-tuned PPI++ is never worse than random and recovers 4.9\%
(supplement).

\paragraph{Cost and robustness.} Counting effort in span decisions (verifying a
highlighted prediction or adding a missed mention), the audit beats
cluster labeling at equal effort in all 16 setting--budget pairs. On WNUT-17, 25 sentences (56 decisions) already beat 1,000 cluster
labels, so cluster labeling would win only if one sentence cost more than
40 cluster labels. The results are stable across four further training
seeds and a Twitter-pretrained checkpoint swap, with WNUT-17 Jackknife2
error at 23.5--27.2\% and audit error at 5.0--5.3\%, and dropping any one
extractor never moves a pool across support regimes (supplement).

\paragraph{Deciding when to audit.} Singleton saturation separates the
regimes on gold units. A threshold fit on two domains
($\widehat{\mathcal S}\approx0.81$--$0.87$) keeps held-out Jackknife2
error within 10\%. On predicted clusters, however, 91--98\% of singletons
are false positives and $\widehat{\mathcal S}$ drops to 0.28--0.73, so no
fixed cutoff transfers to deployment. We therefore audit a 50-sentence
pilot and keep the zero-label estimate only if it falls inside the pilot's
95\% interval. The test rejected every failing estimate (all
WNUT-17 pools and raw-cluster Jackknife2) and kept the accurate
half-support estimates on CoNLL-2003 and BC5CDR in 94--95\% of draws,
beating a 50-sentence audit alone there. When output-only error is
moderate (about 5\%), a 50-sentence pilot rejects it in only 36--49\% of
draws, so a larger pilot is needed.

\paragraph{Recommended protocol.} The results suggest a five-step audit
for a new corpus. (1)~Run several heterogeneous extractors, favoring
complementary families over overlapping ones. (2)~Before any labeling, compute the half-support
proxy $G_s$ for every sentence and fix the sampling design. (3)~Annotate a
uniform 50-sentence pilot and report the zero-label total only if it lies
inside the pilot's 95\% interval. (4)~Otherwise, audit about 100 sentences
under high support and about 500 under weak support, stratifying by
extractor signals at known rates, and use PPI++ when proxy quality is
uncertain. (5)~Report $\widehat N$, $\widehat R$, and their intervals,
together with per-extractor recall from the same labels.

\section{Limitations and Future Work}

Recall is defined relative to the adopted gold standard, so benchmark label
errors carry into $N$; CoNLL++ changes no conclusion on CoNLL-2003, and
other corpora await corrected references. Our equal-effort comparison
counts span decisions, which a timed annotation study would calibrate.
The audit also assumes exhaustive, correct annotation of sampled
sentences; annotator misses bias $\widehat N$ downward, which double
annotation of a subsample can measure.
Pre-annotation and weak-supervision proxies can lower annotation cost
further, and adaptive designs that update strata as labels arrive
\cite{zrnic2024active} could reduce the budget while keeping inclusion
probabilities known. Boundary-tolerant recall needs only a different capture
definition.

\section{Conclusion}

Corpus-level NER recall is primarily a sampling-frame problem. This does
not make output-only estimators wrong, since under high support they are
accurate and a pilot shows when to keep them. It means that
agreement among systems cannot certify what lies outside all of them.
Three implications follow. First, a recall claim should name its frame,
because verifying predicted spans measures precision and says nothing
about mentions every system missed. Second, adding systems does not
substitute for sampling, as an overlapping LLM raised error on WNUT-17.
Third, beyond NER, relation and event extraction and any
evaluation whose population is defined by
model outputs can be audited for completeness only through a sampling
unit that contains every target.

\section{Acknowledgments}
We thank the anonymous reviewers for their helpful comments.
Peng Zhao's work was partially supported by a research gift from
Microsoft Research.


\bibliography{references}

\clearpage
\appendix
\setcounter{secnumdepth}{2}
\renewcommand{\thesection}{S\arabic{section}}
\renewcommand{\thetable}{S\arabic{table}}
\renewcommand{\thefigure}{S\arabic{figure}}
\renewcommand{\theproposition}{S\arabic{proposition}}
\setcounter{section}{0}\setcounter{table}{0}\setcounter{figure}{0}\setcounter{proposition}{0}
\begin{center}{\Large\bfseries Supplementary Material}\end{center}

\section{Overview}

This appendix provides complete proofs, estimator definitions,
experimental details, extended results, uncertainty analyses, and
reproducibility information. It uses the same estimands, matching
rules, extractor pools, and evaluation protocols as the main text.
The material is organized to distinguish oracle diagnostics from
methods that can be used without complete corpus annotation.
Section~\ref{sec:additional} reports additional analyses: the CrossNER low-coverage pools, stratified and targeted
sampling designs, residual variance by stratum, equal-effort annotation
cost, proxy sensitivity, deployable singleton saturation with the pilot
test, and seed, checkpoint, and pool-composition stability.

\section{Notation and Estimators}

Let $N$ be the number of true entity mentions in a fixed corpus and let $M$
be the number of extractors. For mention $i$, let
$X_{im}\in\{0,1\}$ indicate whether extractor $m$ captures the mention
under exact span-and-type matching. Its capture history is

\[
X_i=(X_{i1},\ldots,X_{iM}).
\]

The all-zero history contains entity mentions missed by every extractor.
Define

\[
f_j
=
\sum_{i=1}^{N}
\mathbf{1}
\left[
\sum_{m=1}^{M}X_{im}=j
\right],
\qquad
j=0,\ldots,M.
\]

The observed union and full population satisfy

\[
n=\sum_{j=1}^{M}f_j,
\qquad
N=n+f_0.
\]

Only $f_1,\ldots,f_M$ are available without complete annotation.
When gold mention units define the capture matrix, pooled recall is

\[
R_{\mathrm{pool}}
=
\frac{n}{N},
\]
and estimating recall reduces to estimating $N$ because the oracle
captured count $n$ is known. This reduction does not hold directly in
deployment: predicted clusters include false positives, boundary errors,
and type errors, so their number is not the true captured count.
Representative sentence auditing therefore estimates both the captured
total $C$ and the mention total $N$.

\subsection{Nonparametric Estimators}

The observed-union estimator is

\[
\widehat N_{\mathrm{obs}}=n.
\]

The incidence-based Chao2 estimator and its bias-corrected form are

\[
\widehat N_{\mathrm{Chao2}}
=
n+\frac{M-1}{M}\frac{f_1^2}{2f_2}
\]

and

\[
\widehat N_{\mathrm{Chao2BC}}
=
n+\frac{M-1}{M}
\frac{f_1(f_1-1)}{2(f_2+1)}.
\]

The first-order and second-order incidence jackknife estimators are

\[
\widehat N_{\mathrm{J1}}
=
n+\frac{M-1}{M}f_1
\]

and

\[
\widehat N_{\mathrm{J2}}
=
n+\frac{2M-3}{M}f_1
-
\frac{(M-2)^2}{M(M-1)}f_2.
\]

These estimators extrapolate from the lower tail of the observed
capture-frequency distribution. Jackknife2 is motivated by
heterogeneous capture under model $M_h$ and uses singleton and
doubleton frequencies \cite{burnham1978estimation}. Its accuracy still
depends on the support, heterogeneity, and dependence structure of the
extractor pool.

No output-only estimator can recover a subpopulation with zero capture
probability under every extractor without additional assumptions or a
broader sampling frame.

\subsection{Log-Linear Estimation}

Log-linear multiple-systems estimation models the observed nonzero
capture-pattern counts as Poisson variables. Candidate models contain
extractor-specific main effects and selected pairwise interactions.
Models are ranked by AIC, and the selected model predicts the missing
all-zero count $\widehat\mu_{\mathbf{0}}$. The resulting estimate is

\[
\widehat N_{\mathrm{LL}}
=
n+\widehat\mu_{\mathbf{0}}.
\]

The estimate depends on the candidate interaction set and the model
selection procedure. Log-linear estimation can extrapolate beyond the
observed union under its fitted structural assumptions, but it cannot
identify an unsupported population from observed histories alone.

\subsection{Singleton Saturation}

Observed support is summarized by

\[
\widehat{\mathcal S}
=
1-\frac{f_1}{n}.
\]

Higher values indicate that a larger proportion of observed units is
supported by multiple extractors. The statistic is related to
sample-coverage ideas but is explicitly not classical Good-Turing coverage
because $n$ counts distinct observed units rather than capture
incidences \cite{efron1976estimating,chao2012coverage}.

Gold entity mentions define the capture units in oracle analysis. Predicted
clusters define them in deployment. The statistic requires no labels
once these units have been formed. Structural missed mass does not
affect it, while false-positive singletons can substantially distort
it. Singleton saturation is therefore an uncalibrated warning signal
rather than an estimate of recall.

\section{Complete Theoretical Results}

The realized capture matrix is fixed for a given corpus and extractor
pool. Probabilistic statements below refer to a superpopulation over
entity mentions or comparable corpus realizations.

\subsection{Dependence Bias}

Consider two extractors with marginal capture probabilities $p_1$ and
$p_2$ and joint capture probability $p_{12}$. Let $n_1$ and $n_2$ be
their capture counts and let $m_{12}$ be their overlap. The Petersen
estimator is

\[
\widehat N_{12}
=
\frac{n_1n_2}{m_{12}}.
\]

\begin{proposition}[Asymptotic dependence bias]
\label{prop:dependence-supp}
Assume that the empirical capture proportions converge to their
superpopulation probabilities and that $p_{12}>0$. Then

\[
\frac{\widehat N_{12}}{N}
\xrightarrow{p}
\frac{p_1p_2}{p_{12}}.
\]

If $p_{12}\geq p_1p_2$, the limiting ratio is at most one.
\end{proposition}

\begin{proof}
Convergence of the empirical proportions gives

\[
\frac{n_1}{N}\xrightarrow{p}p_1,
\qquad
\frac{n_2}{N}\xrightarrow{p}p_2,
\qquad
\frac{m_{12}}{N}\xrightarrow{p}p_{12}.
\]

The continuous mapping theorem yields

\[
\frac{\widehat N_{12}}{N}
=
\frac{(n_1/N)(n_2/N)}{m_{12}/N}
\xrightarrow{p}
\frac{p_1p_2}{p_{12}}.
\]

The inequality follows from $p_{12}\geq p_1p_2$.
\end{proof}

\begin{corollary}[Population lift]
\label{cor:lift-supp}
For $p_1p_2>0$, define

\[
L_{12}
=
\frac{p_{12}}{p_1p_2}.
\]

Then

\[
\frac{\widehat N_{12}}{N}
\xrightarrow{p}
\frac{1}{L_{12}}.
\]

For a fixed capture table, the estimators satisfy the algebraic identity $\widehat N_{12}/N = 1/L_{12}$ exactly. For $L_{12}\geq1$, the asymptotic relative underestimation is

\[
\frac{L_{12}-1}{L_{12}}.
\]
\end{corollary}

\begin{proof}
Substitution of $p_{12}=L_{12}p_1p_2$ into
Proposition~\ref{prop:dependence-supp} gives the limiting ratio
$1/L_{12}$. Subtracting this ratio from one gives the stated
underestimation.
\end{proof}

Population lift is an oracle diagnostic. In terms of capture counts,

\[
L_{12}
=
\frac{Nm_{12}}{n_1n_2},
\]

so its calculation requires the gold population total. It
is a reparameterization of pairwise asymptotic bias but does not provide a
deployment-time correction. Table~\ref{tab:lift-results} later in this supplement illustrates this algebraic decomposition across pairs of differing lift, demonstrating the bias mechanism rather than an independent empirical prediction.

\subsection{Structural Missed Mass}

Partition the population into $N_R$ reachable entity mentions and $N_0$
structural zeros. Let

\[
N=N_R+N_0,
\qquad
\rho=\frac{N_0}{N}.
\]

Reachable entity mentions have positive capture probability under at least
one extractor. Structural zeros have zero capture probability under
every extractor in the specified pool.

\begin{proposition}[Non-identifiability of structural missed mass]
\label{prop:nonident-supp}
Two populations with the same reachable entity mentions but different
structural-zero populations induce the same distribution over observed
nonzero capture histories. The full population total is therefore not
identifiable from extractor outputs alone.

If the larger population has structural fraction $\rho$, the minimax
absolute relative error over these two observationally equivalent
populations is

\[
\frac{\rho}{2-\rho}.
\]
\end{proposition}

\begin{proof}
Let the smaller population contain only the reachable entity mentions and let
the larger population contain the same reachable entity mentions together
with structural zeros. Their totals are

\[
N^{(1)}=N_R,
\qquad
N^{(2)}=\frac{N_R}{1-\rho}.
\]

The additional entity mentions in $N^{(2)}$ never appear in a nonzero capture
history. The two populations therefore induce the same observed-data
distribution.

An output-only estimator must return the same value $a$ under both
populations. Its minimum worst-case absolute relative error is

\[
\min_a
\max
\left\{
\frac{|a-N^{(1)}|}{N^{(1)}},
\frac{|a-N^{(2)}|}{N^{(2)}}
\right\}.
\]

The minimizer lies between the two totals and equalizes the two
relative errors. It is

\[
a^*
=
\frac{2N^{(1)}N^{(2)}}{N^{(1)}+N^{(2)}}.
\]

The resulting error is

\[
\frac{N^{(2)}-N^{(1)}}{N^{(2)}+N^{(1)}}
=
\frac{\rho}{2-\rho}.
\]
\end{proof}

\begin{corollary}[Observed-union error]
\label{cor:union-supp}
If the structural fraction is $\rho$, then the observed union has
absolute relative error at least $\rho$.
\end{corollary}

\begin{proof}
The observed union contains at most the reachable population, so

\[
n\leq N_R=(1-\rho)N.
\]

Therefore,

\[
\frac{N-n}{N}
\geq
\rho.
\]
\end{proof}

The minimax lower bound and the observed-union bound address different
questions. The minimax result permits an estimator to hedge between
two observationally equivalent totals. The observed-union result
describes the error of a specific estimator. A method that recovers
the reachable population but not the structural zeros has relative
error $\rho$ against the larger population.

A mention missed by all evaluated extractors need not be structural. Dependence, capture
heterogeneity, model misspecification, and finite-sample variation can
also produce residual error. The proposition establishes that output
overlap cannot certify completeness outside the support of the
specified extractor design.

\subsection{Sentence Residual Correction and Recall Estimation}

Let the corpus contain $S$ sentences. For sentence $s$, let $Y_s$ be
the true mention count and let $G_s$ be a fixed extractor-derived
proxy. The proxy is constructed before audited labels are observed.
For a simple random sample $A$ of $m$ sentences without replacement,
define

\[
R_s=Y_s-G_s
\]

and

\[
\widehat N_{\mathrm{PPI}}
=
\sum_{s=1}^{S}G_s
+
\frac{S}{m}\sum_{s\in A}(Y_s-G_s).
\]
This is the finite-population difference estimator \cite{sarndal1992model}
and an instance of prediction-powered inference
\cite{angelopoulos2023prediction}.

\begin{proposition}[Unbiased sentence residual correction]
\label{prop:ppi-supp}
Under simple random sampling without replacement,

\[
\mathbb{E}
\left[
\widehat N_{\mathrm{PPI}}
\right]
=
N.
\]

If

\[
S_R^2
=
\frac{1}{S-1}
\sum_{s=1}^{S}(R_s-\overline R)^2,
\]

then

\[
\operatorname{Var}
\left(
\widehat N_{\mathrm{PPI}}
\right)
=
\frac{S^2}{m}
\left(1-\frac{m}{S}\right)
S_R^2.
\]
\end{proposition}

\begin{proof}
The sample residual mean is unbiased for the finite-population
residual mean, so

\[
\mathbb{E}
\left[
\frac{1}{m}\sum_{s\in A}R_s
\right]
=
\frac{1}{S}\sum_{s=1}^{S}R_s.
\]

It follows that

\[
\mathbb{E}
\left[
\widehat N_{\mathrm{PPI}}
\right]
=
\sum_{s=1}^{S}G_s
+
\sum_{s=1}^{S}(Y_s-G_s)
=
\sum_{s=1}^{S}Y_s
=
N.
\]

Under simple random sampling without replacement,

\[
\operatorname{Var}
\left(
\frac{1}{m}\sum_{s\in A}R_s
\right)
=
\left(1-\frac{m}{S}\right)
\frac{S_R^2}{m}.
\]

Multiplication by $S^2$ gives the stated variance.
\end{proof}

We extend this to estimate recall. Let $C$ be the total true entity mentions that are captured by at least one system (i.e., $n$ in the gold frame), with $C_s$ the number of such mentions in sentence $s$, and proxy $G_s^C$ for captured counts.

\begin{proposition}[Variance of the recall estimator]
\label{prop:recall-supp}
Let $\widehat C_{\mathrm{PPI}}$ be the difference estimator

\[
\widehat C_{\mathrm{PPI}}
=
\sum_{s=1}^{S}G_s^C
+
\frac{S}{m}\sum_{s\in A}(C_s-G_s^C).
\]
Then $\widehat C_{\mathrm{PPI}}$ is design-unbiased for $C$, and

\[
\widehat R
=
\frac{\widehat C_{\mathrm{PPI}}}
     {\widehat N_{\mathrm{PPI}}}
\]
is design-consistent for $R=C/N$.

Let

\[
E_s=(C_s-G_s^C)-R(Y_s-G_s)
\]
and let $S_E^2$ denote its finite-population variance. A first-order
linearization gives

\[
\operatorname{Var}(\widehat R)
\approx
\frac{1}{N^2}
\frac{S^2}{m}
\left(1-\frac{m}{S}\right)
S_E^2.
\]
A design-based variance estimate replaces $R$, $N$, and $S_E^2$ with
$\widehat R$, $\widehat N_{\mathrm{PPI}}$, and the sample variance of the
corresponding estimated linearized residuals.
\end{proposition}

\begin{proof}
Design-unbiasedness of $\widehat C_{\mathrm{PPI}}$ follows from
Proposition~\ref{prop:ppi-supp} after replacing $Y_s$ with $C_s$ and $G_s$ with $G_s^C$.
Because $\widehat N_{\mathrm{PPI}}$ and $\widehat C_{\mathrm{PPI}}$
consistently estimate $N$ and $C$, their ratio is design-consistent for
$R=C/N$. Applying a first-order Taylor linearization to the ratio of the
two difference estimators gives the stated variance approximation.
\end{proof}

The proxy need not be calibrated for unbiasedness. Proxy quality
affects the residual variance and therefore the precision achieved at
a given annotation budget. Sentence sampling can observe entity mentions
missed by every extractor, while cluster sampling remains restricted
to the prediction universe. In our experiments, we use the special case $G_s^C=G_s$.

\subsection{Jackknife Sensitivity to False Singletons}

False-positive predictions from extractors predominantly inflate the singleton frequency $f_1$.

\begin{proposition}[Jackknife sensitivity to false singletons]
\label{prop:singleton-contamination}
Suppose false-positive predictions add $q$ spurious singletons to the observed capture table, so $f_1' = f_1 + q$. Then the Jackknife2 population estimate increases by
\[
\frac{3(M-1)}{M}q.
\]
\end{proposition}

\begin{proof}
By definition, the Jackknife2 estimator is
\[
\widehat{N}_{\mathrm{J2}}
= n
+ \frac{2M-3}{M}f_1
- \frac{(M-2)^2}{M(M-1)}f_2.
\]
The spurious singletons increase both $n$ and $f_1$ by $q$. Substituting these increments gives
\[
\begin{aligned}
\Delta\widehat N_{\mathrm{J2}}
&= \widehat N_{\mathrm{J2}}' - \widehat N_{\mathrm{J2}} \\
&= q + \frac{2M-3}{M}q \\
&= q\left(1+\frac{2M-3}{M}\right) \\
&= \frac{3(M-1)}{M}q.
\end{aligned}
\]
\end{proof}

This multiplier dictates the catastrophic failure of raw predicted clusters. The sensitivity slope increases with the number of extractors in the pool:
\begin{itemize}
    \item For $M=3$, the multiplier is $2.0$.
    \item For $M=6$, the multiplier is $2.5$.
    \item For $M=7$, the multiplier is $\approx 2.57$.
    \item For $M=10$, the multiplier is $2.7$.
\end{itemize}

On CoNLL-2003 ($M=6$), the gold capture table contains 153 true singletons, but raw predicted reconciliation produces 5,790 singleton clusters ($q \approx 5,637$). Applying the $M=6$ multiplier of $2.5 \times 5,637 \approx 14,092$, meaning over 14,000 artificial mentions are added to the estimate, explaining the extreme overestimation ($>100\%$ relative error) observed prior to filtering or adjustment.

\section{Experimental Details}

\subsection{Evaluation Settings}

\begin{table}[htbp]
\centering
\footnotesize
\setlength{\tabcolsep}{4pt}
\renewcommand{\arraystretch}{1.08}
\begin{tabular}{@{}llrrrr@{}}
\toprule
Dataset & Setting & Sent. & $M$ & $N$ & Recall \\
\midrule
CoNLL & Full & 3,453 & 6 & 5,648 & .970 \\
CoNLL & 500+LLM & 500 & 7 & 983 & .991 \\
BC5CDR & Full & 4,798 & 6 & 9,809 & .966 \\
BC5CDR & 500+LLM & 500 & 7 & 1,007 & .973 \\
WNUT & Full & 1,287 & 6 & 1,079 & .609 \\
WNUT & 500+LLM & 500 & 7 & 429 & .737 \\
WNUT & Full+LLM & 1,287 & 7 & 1,079 & .719 \\
\midrule
CrossNER AI & Full / 50 & 431 & 6 & 1,809 & .786 / .629 \\
CrossNER Lit. & Full / 50 & 416 & 6 & 2,266 & .828 / .737 \\
CrossNER Music & Full / 50 & 465 & 6 & 3,336 & .849 / .777 \\
CrossNER Pol. & Full / 50 & 651 & 6 & 4,209 & .885 / .771 \\
CrossNER Sci. & Full / 50 & 543 & 6 & 3,089 & .829 / .640 \\
\bottomrule
\end{tabular}
\caption{Evaluation settings. Recall is the fraction of gold entity mentions
captured by at least one extractor. For CrossNER, Full and 50 denote pools
trained on the full in-domain training split or on its first 50
sentences; both are evaluated on the test split.}
\label{tab:dataset-settings}
\end{table}

The evaluation covers CoNLL-2003, BC5CDR, and WNUT-17
\cite{tjongkimsang2003conll,li2016bc5cdr,derczynski2017results},
which represent newswire, biomedical text, and social media, and the
five CrossNER domains \cite{liu2021crossner}.
Table~\ref{tab:dataset-settings} summarizes the seven original settings
and the ten CrossNER pools.

The four full-corpus settings evaluate corpus-scale estimation. The
three 500+LLM settings add the prompted extractor on fixed
500-sentence subsets. Complete annotation of these subsets is used
only for evaluation. It is not treated as a limited-label audit.

CrossNER adds low-support pools beyond WNUT-17. Its training splits hold
100 sentences (AI, literature, music) or 200 (politics, science). The six
non-LLM extractor families are trained on each full split, and again on
its first 50 sentences, which lowers pooled recall to the WNUT-17 level.
Transformers are fine-tuned for 20 epochs with seed 42. CrossNER
sentences are long, so every test sentence receives at least one
prediction.

\subsection{Extractor Pool}

\begin{table}[htbp]
\centering
\footnotesize
\setlength{\tabcolsep}{3pt}
\renewcommand{\arraystretch}{1.08}
\begin{tabular}{
@{}
>{\raggedright\arraybackslash}p{0.28\columnwidth}
>{\raggedright\arraybackslash}p{0.64\columnwidth}
@{}}
\toprule
Extractor & Role \\
\midrule
Gazetteer & Training-set lexical dictionary \\
CRF & Feature-based sequence tagger \\
spaCy or scispaCy & Off-the-shelf neural tagger \\
BERT & Transformer token classifier \\
BERT-CRF & Transformer with structured decoding \\
RoBERTa or BioBERT & Domain-specific transformer \\
GPT-4o-mini & Prompt-based extractor \\
\bottomrule
\end{tabular}
\caption{Extractor families used in the auditing pools. The final
transformer is selected according to the corpus domain.}
\label{tab:extractors}
\end{table}

\begin{table*}[htbp]
\centering
\scriptsize
\setlength{\tabcolsep}{4pt}
\renewcommand{\arraystretch}{1.08}
\begin{tabular}{@{}lcccccccc@{}}
\toprule
Setting & Gaz. & CRF & spaCy & BERT & BERT-CRF &
RoBERTa or BioBERT & LLM & Union \\
\midrule
CoNLL full
& 2,918 & 4,620 & 3,143 & 5,176 & 5,173 & 5,245 & n/a & 5,477 \\
WNUT full+LLM
& 20 & 105 & 216 & 555 & 463 & 406 & 597 & 776 \\
BC5CDR 500+LLM
& 579 & 745 & 812 & 910 & 914 & 921 & 758 & 980 \\
\bottomrule
\end{tabular}
\caption{Individual gold-mention coverage in representative settings.
The corresponding population totals are 5,648 for CoNLL, 1,079 for
WNUT-17, and 1,007 for BC5CDR.}
\label{tab:extractor-coverage}
\end{table*}

The pool combines lexical, feature-based, neural, and prompted
extractors. Table~\ref{tab:extractors} records the system families and
their roles. The transformer checkpoints are \texttt{bert-base-cased}
and \texttt{roberta-base} on CoNLL-2003 and CrossNER, PubMedBERT (base, uncased, abstract and full text) and BioBERT v1.1 on BC5CDR, and
\texttt{roberta-base} and \texttt{bert-base-cased} on WNUT-17. The first
checkpoint backs both the BERT and BERT-CRF extractors, and the second
is the domain-specific transformer. The spaCy extractor uses
\texttt{en\_core\_web\_sm}, replaced by the scispaCy model
\texttt{en\_ner\_bc5cdr\_md} on BC5CDR. Transformers are trained with
seed 42, and LLM extractors run at temperature 0. Training
configurations, cached predictions, and model snapshots are included in
the accompanying archive.

Table~\ref{tab:extractor-coverage} reports individual gold-mention
coverage for representative settings. The union improves coverage
substantially, although the remaining shared-miss population is much
larger on WNUT-17.

\subsection{Prompted Extraction}

The prompted extractor uses GPT-4o-mini
\cite{openai2024gpt4omini}. It receives tokenized sentences and
returns one BIO tag per token using the dataset-specific label set.
Few-shot examples are selected deterministically from the training
split to cover the entity types. The prompt format is shown below.

{\footnotesize
\begin{verbatim}
You are a named entity recognition system.
Label each input token using BIO tagging.
Use only the supplied dataset labels.
Return one token and one tag on each line.
Do not include explanations.

[few-shot examples from the training split]
\end{verbatim}
}

The prompt structure is fixed across datasets. Only the tag inventory
and training examples change. Test outcomes are not used for prompt
selection. Model versions, decoding parameters, examples, parsing
rules, and cached outputs are included in the archive.

\subsection{Matching and Predicted Clusters}

An extractor captures a gold mention only when its predicted span and
entity type exactly match the gold span and type. Boundary and type
errors do not count as captures.

Practical estimation reconciles identical sentence-level spans and
types into predicted clusters

\[
c=(s,\mathrm{start},\mathrm{end},\mathrm{type}).
\]

The agreement count $r_c$ is the number of extractors contributing the
same prediction. These clusters contain false positives, boundary
errors, and type errors that are absent from oracle gold capture
matrices.

\subsection{Practical Estimators}

Agreement thresholding estimates the population as

\[
\widehat N_{\geq k}
=
\sum_{c\in\mathcal C}
\mathbf{1}[r_c\geq k].
\]

The deployable half-support rule uses

\[
k_{\mathrm{half}}
=
\left\lceil\frac{M}{2}\right\rceil.
\]

For even $M$ this is not a strict majority; with six systems it
retains clusters found by three.

The swept-best threshold uses the gold total and is reported only as
an oracle sensitivity diagnostic.

Cluster adjustment estimates the probability that a predicted cluster
is true within each agreement stratum. With

\[
\widehat\pi_j
\approx
\Pr(Y_c=1\mid r_c=j),
\]

the adjusted capture frequency is

\[
\widehat f_j
=
|\mathcal C_j|\widehat\pi_j.
\]

Jackknife2 is then applied to the adjusted frequencies. This procedure
corrects membership error among observed clusters but cannot observe
entity mentions outside the prediction universe.

For sentence residual correction, $G_s$ is the number of
half-supported clusters in sentence $s$, those found by at least
$\lceil M/2\rceil$ extractors. The proxy is fixed before
the sentence sample is drawn. Sentence annotations are exhaustive
within each sampled sentence.

Unassisted random sentence sampling uses the Horvitz-Thompson
estimator

\[
\widehat N_{\mathrm{Random}}
=
\frac{S}{m}
\sum_{s\in A}Y_s.
\]

It is unbiased under the same sampling design but does not use the
extractor-derived proxy to reduce variance.

\subsection{Metrics and Uncertainty}

Population estimates are evaluated by absolute relative error

\[
\operatorname{ARE}(\widehat N)
=
\frac{|\widehat N-N|}{N}.
\]

Gold-matrix uncertainty is estimated with 2,000 sentence-block
bootstrap resamples. These intervals measure resampling variability
and do not account for systematic capture-model bias.

Randomized label-budget methods use 1,000 Monte Carlo draws. We report
mean absolute relative error and 95\% Monte Carlo confidence intervals
for the reported mean. These intervals quantify Monte Carlo precision.
They are not confidence intervals for the unknown population total and
do not apply to deterministic zero-label estimates.

\section{Extended Oracle Results}

\subsection{Population Estimates and Bootstrap Intervals}

\begin{table*}[htbp]
\centering
\footnotesize
\setlength{\tabcolsep}{4pt}
\renewcommand{\arraystretch}{1.08}
\begin{tabular}{@{}lrrrrrrl@{}}
\toprule
Setting & $N$ & $n$ & Unseen & Recall & Union err. & J2 err. &
J2 interval \\
\midrule
CoNLL full
& 5,648 & 5,477 & 171 & .970 & 3.03 & 0.11 &
[5,597, 5,688] \\
CoNLL 500+LLM
& 983 & 974 & 9 & .991 & 0.92 & 0.21 &
[971, 1,001] \\
BC5CDR full
& 9,809 & 9,480 & 329 & .966 & 3.35 & 1.26 &
[9,628, 9,749] \\
BC5CDR 500+LLM
& 1,007 & 980 & 27 & .973 & 2.68 & 1.05 &
[979, 1,016] \\
WNUT full
& 1,079 & 657 & 422 & .609 & 39.11 & 23.48 &
[771, 880] \\
WNUT 500+LLM
& 429 & 316 & 113 & .737 & 26.34 & 9.41 &
[355, 421] \\
WNUT full+LLM
& 1,079 & 776 & 303 & .719 & 28.08 & 7.13 &
[947, 1,059] \\
\bottomrule
\end{tabular}
\caption{Oracle capture-matrix results. Errors are absolute relative
errors in percent. Intervals are 95\% sentence-block bootstrap
intervals for the Jackknife2 population estimate.}
\label{tab:oracle-results}
\end{table*}

Table~\ref{tab:oracle-results} reports oracle capture-matrix
diagnostics and Jackknife2 bootstrap intervals. CoNLL and BC5CDR have
high observed support and low Jackknife2 error. WNUT-17 remains more
difficult under every evaluated pool.

Bootstrap intervals can exclude the true total when systematic bias
remains. This occurs in the low-support WNUT-17 settings and is
consistent with unsupported mass and capture-model misspecification.
The intervals should therefore be interpreted as estimates of
resampling variability under the observed extractor design rather
than as guarantees of total-error coverage.

\subsection{Estimator Comparison}

\begin{table*}[htbp]
\centering
\footnotesize
\setlength{\tabcolsep}{5pt}
\renewcommand{\arraystretch}{1.08}
\begin{tabular}{@{}lrrrrrr@{}}
\toprule
Setting & Union & Chao2 & Chao2BC & J1 & J2 & Log-linear \\
\midrule
CoNLL full
& 3.03 & 1.60 & 1.62 & 0.77 & \textbf{0.11} & 2.96 \\
CoNLL 500+LLM
& 0.92 & 0.45 & 0.50 & 0.39 & \textbf{0.21} & 0.90 \\
BC5CDR full
& 3.35 & 2.51 & 2.52 & \textbf{1.26} &
\textbf{1.26} & 3.35 \\
BC5CDR 500+LLM
& 2.68 & 1.99 & 2.06 & 1.15 & \textbf{1.05} & 2.68 \\
WNUT full
& 39.11 & 31.66 & 31.76 & 26.83 & \textbf{23.48} & 35.01 \\
WNUT 500+LLM
& 26.34 & 16.81 & 17.20 & 14.15 & \textbf{9.41} & 24.72 \\
WNUT full+LLM
& 28.08 & 16.55 & 16.70 & 12.83 & \textbf{7.13} & 25.60 \\
\bottomrule
\end{tabular}
\caption{Oracle estimator comparison. Values are absolute relative
errors in percent. Bold values indicate the lowest error in each row.}
\label{tab:estimator-comparison}
\end{table*}

Table~\ref{tab:estimator-comparison} compares the observed union,
Chao2, Jackknife1, Jackknife2, and the selected log-linear estimator.
Jackknife2 has the lowest or tied-lowest error in the seven evaluated
settings. This is an empirical result for the evaluated pools rather
than a universal estimator ranking.

The selected log-linear models generally predict small all-zero cells
and remain close to the observed union. Their performance depends on
the candidate interactions and AIC selection. Jackknife2 performs
better in these experiments, particularly when singleton and doubleton
frequencies provide information about the reachable tail.

\section{Dependence and Pool-Composition Diagnostics}

\subsection{Population Lift}

\begin{figure*}[htbp]
    \centering
    \includegraphics[width=0.32\linewidth]{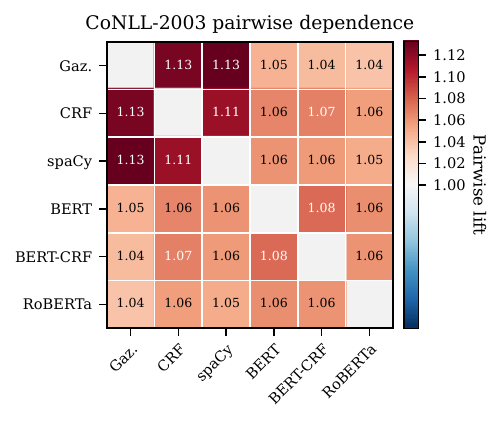}%
    \hfill
    \includegraphics[width=0.32\linewidth]{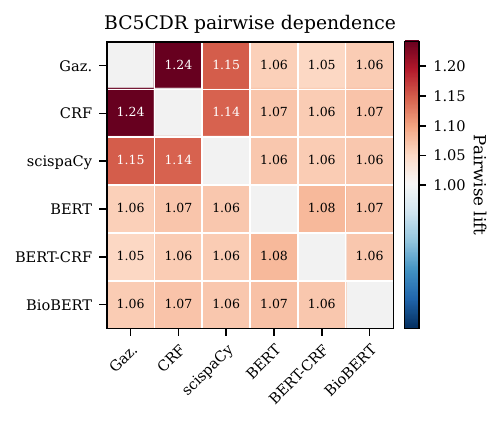}%
    \hfill
    \includegraphics[width=0.32\linewidth]{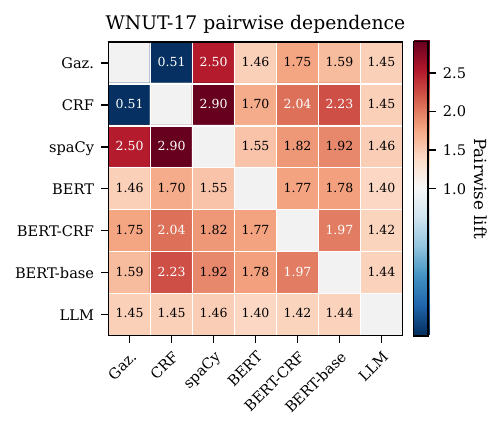}
    \caption{Pairwise dependence among extractor captures for
    CoNLL-2003, BC5CDR, and WNUT-17. The statistic and scale are shown
    within each panel. The alternative tagger is RoBERTa for CoNLL-2003, BioBERT for BC5CDR, and a separately fine-tuned BERT-base for WNUT-17. Dependence varies across extractor pairs and
    corpus domains.}
    \label{fig:dependence-heatmaps}
\end{figure*}

\begin{table}[htbp]
\centering
\footnotesize
\setlength{\tabcolsep}{4pt}
\renewcommand{\arraystretch}{1.1}
\begin{tabular}{@{}llrrrr@{}}
\toprule
Dataset & Pair & $\phi$ & $L$ & Pred. & Obs. \\
\midrule
BC5CDR & BERT and BERT-CRF & .768 & 1.08 & 7.4 & 7.2 \\
BC5CDR & CRF and gazetteer & .501 & 1.24 & 19.4 & 19.5 \\
CoNLL & BERT and BERT-CRF & .821 & 1.08 & 7.4 & 7.0 \\
CoNLL & CRF and gazetteer & .276 & 1.13 & 11.5 & 11.2 \\
\bottomrule
\end{tabular}
\caption{Oracle population-lift diagnostics. Predicted and observed
pairwise underestimation are percentages. This table illustrates this algebraic decomposition across pairs of differing lift. For a fixed capture table, the predicted asymptotic error is algebraically equivalent to the observed pairwise error up to rounding. This demonstrates the bias mechanism rather than presenting an independent empirical prediction.}
\label{tab:lift-results}
\end{table}

Table~\ref{tab:lift-results} illustrates the relationship between
population lift and pairwise Petersen error. The predicted asymptotic
error closely matches the observed pairwise error.

The comparison shows why marginal correlation does not determine
pairwise bias. BERT and BERT-CRF have greater correlation, while the
CRF and gazetteer pair has greater population lift and
underestimation. Lift normalizes joint capture by marginal coverage.

Figure~\ref{fig:dependence-heatmaps} provides the complete pairwise
dependence diagnostics for the three corpora. Dependence is
heterogeneous across extractor pairs and domains. The extractor pools
should therefore not be treated as collections of independent or
exchangeable capture occasions.

The heatmaps characterize observed pairwise relationships but do not
provide a deployment-time correction. Population lift additionally
depends on the gold population total, as shown in
Corollary~\ref{cor:lift-supp}. Higher-order dependence may also remain
even when a pairwise diagnostic is small.

\subsection{Extractor-Pool Composition}

\begin{figure*}[htbp]
    \centering
    \includegraphics[width=0.32\linewidth]{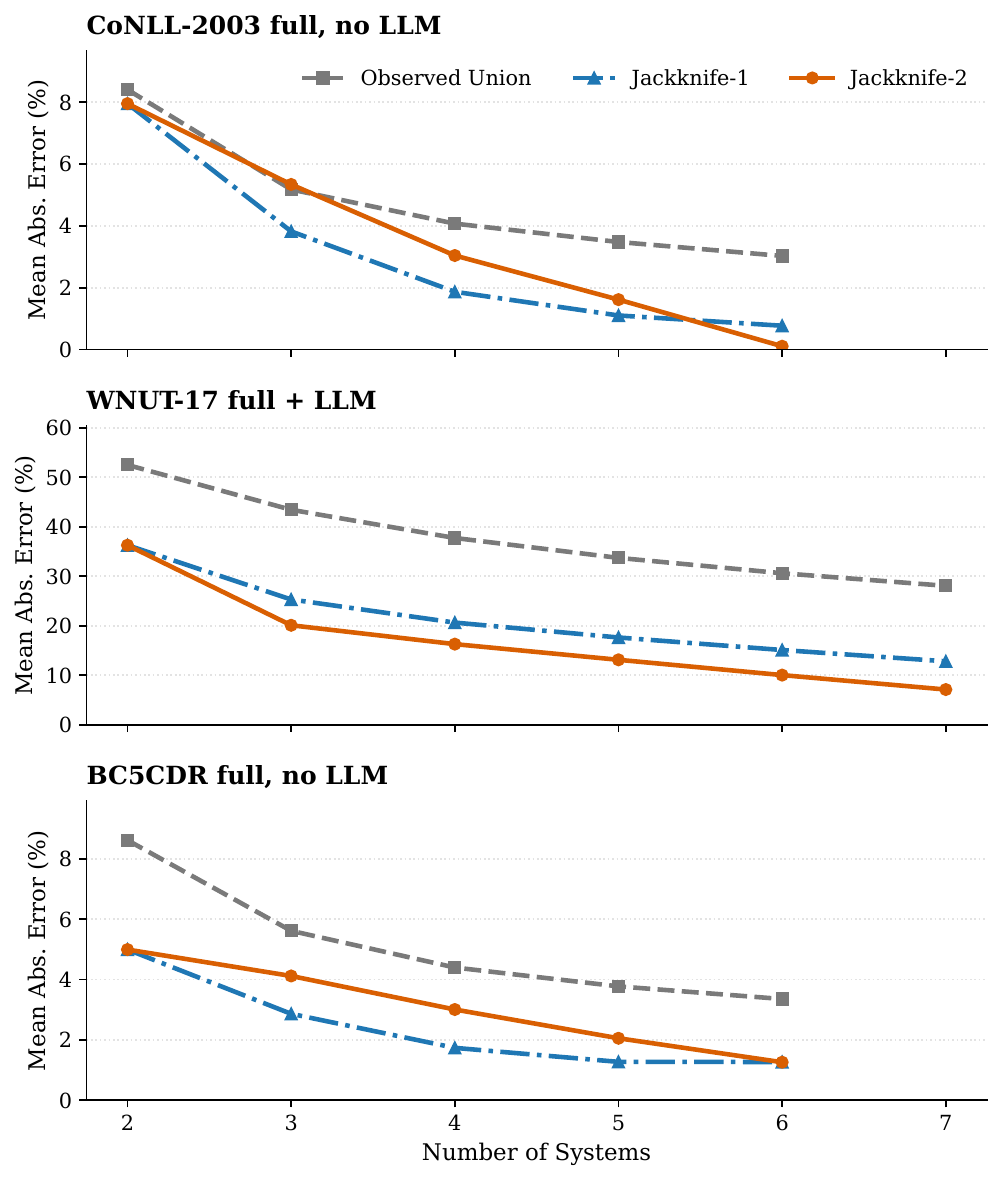}%
    \hfill
    \includegraphics[width=0.32\linewidth]{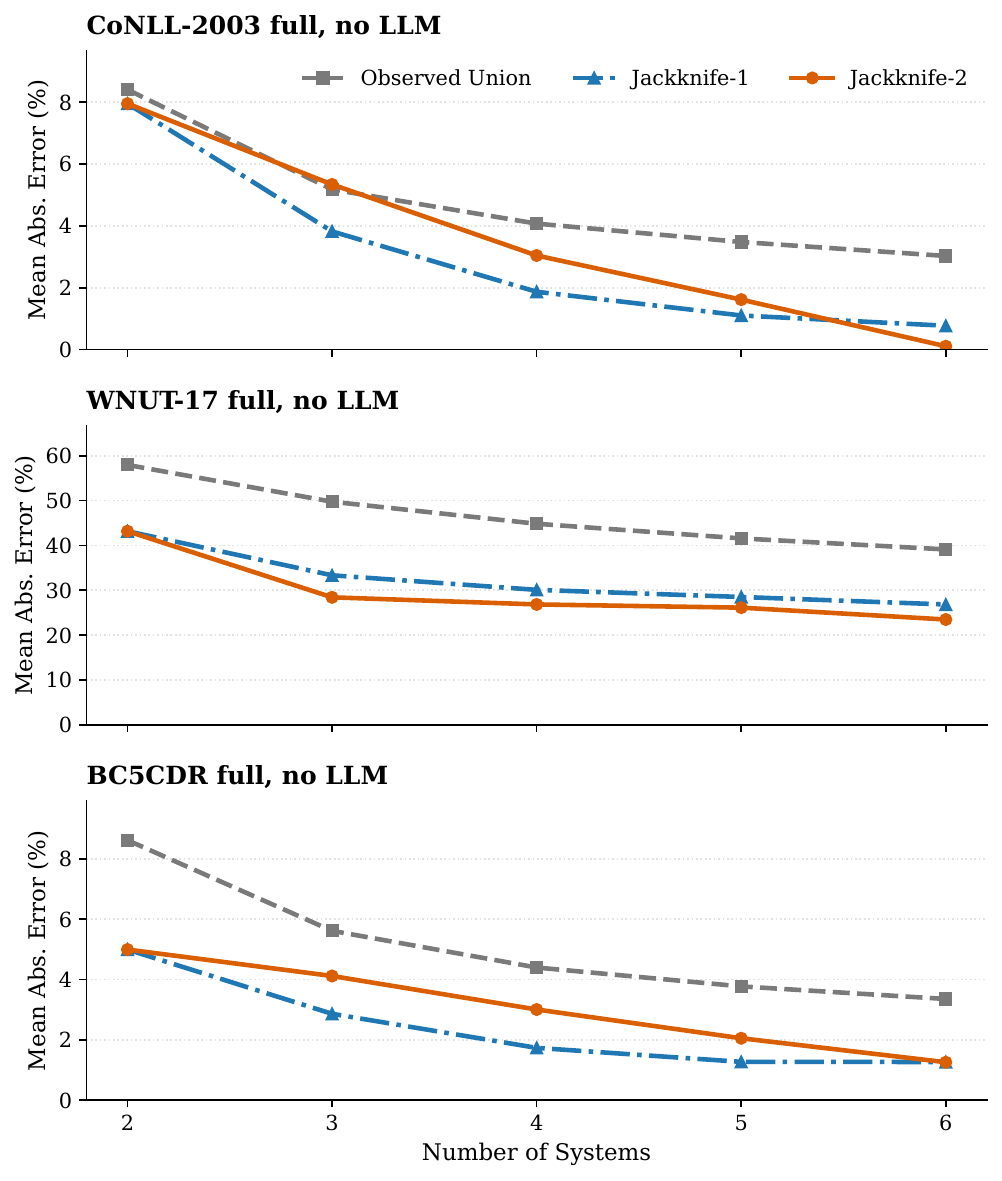}%
    \hfill
    \includegraphics[width=0.32\linewidth]{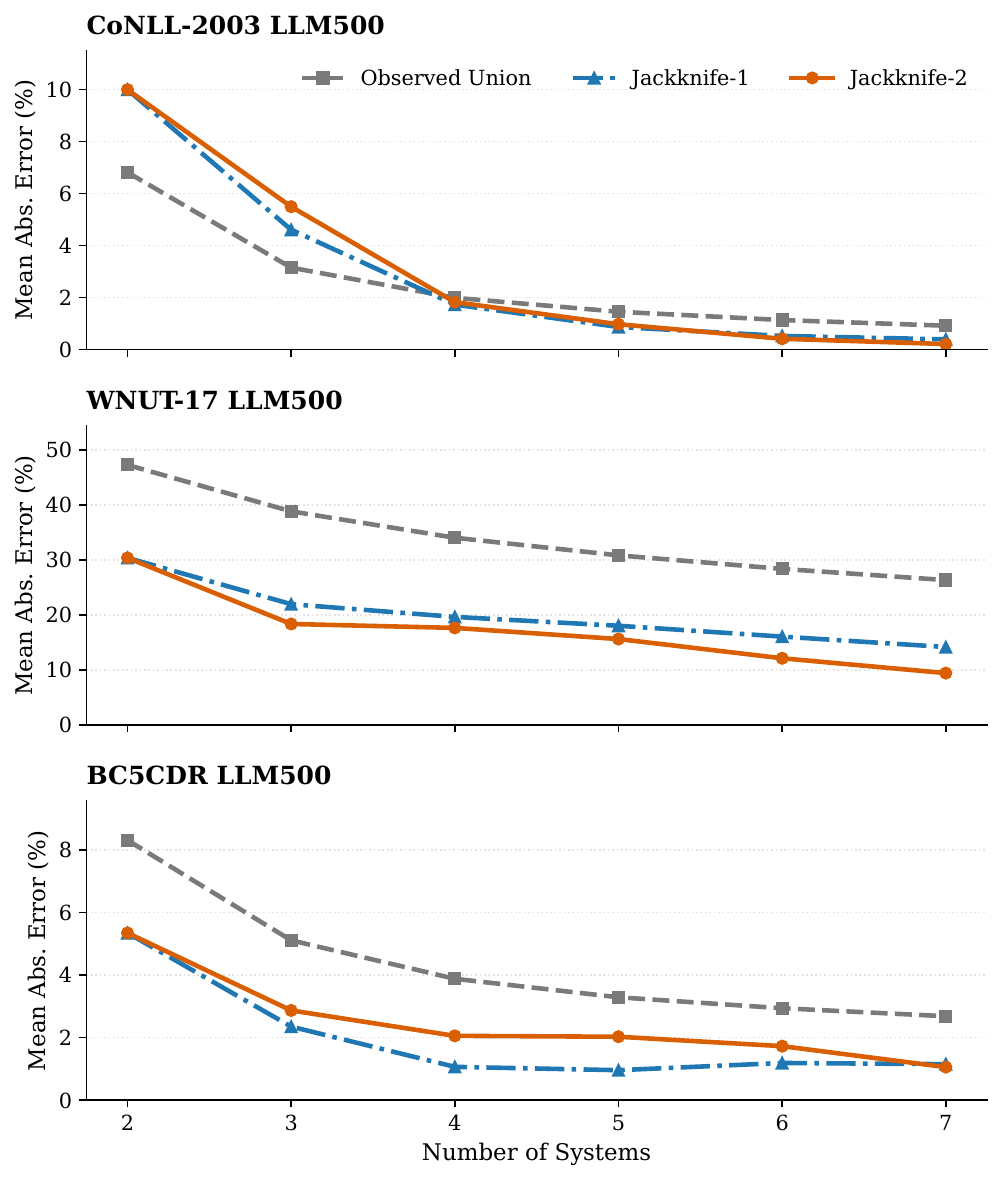}
    \caption{Jackknife2 error under changes to extractor-pool size and
    composition. The panels report the principal full-pool analysis,
    the analysis without the prompted LLM extractor, and the fixed
    500-sentence LLM settings (Note: panel titles use the label LLM500 for the 500+LLM settings). The effect of adding systems depends on
    their coverage and overlap with the existing pool.}
    \label{fig:pool-ablation}
\end{figure*}

Figure~\ref{fig:pool-ablation} reports the complete extractor-pool
ablations. The panels summarize the principal full-pool analysis, the
full-corpus analysis without a prompted LLM, and the fixed
500-sentence LLM settings.

The number of extractors alone does not determine estimation quality.
Adding a system changes the observed union, the singleton and doubleton
frequencies, and the dependence structure. A new extractor is most
informative when it captures entity mentions that receive limited support
from the existing pool. An extractor whose captures largely duplicate
those of existing systems can change the Jackknife2 estimate without
materially reducing shared missed mass.

The extractor subsets are drawn from the same corpora and are not
independent replications. These results establish sensitivity to pool
composition rather than a universal monotonic relationship between
pool size and estimator accuracy.

\subsection{Singleton Saturation}

\begin{table}[htbp]
\centering
\footnotesize
\setlength{\tabcolsep}{5pt}
\renewcommand{\arraystretch}{1.1}
\begin{tabular}{@{}lrrrr@{}}
\toprule
Setting & $n$ & $f_1$ & $\widehat{\mathcal S}$ & J2 err. \\
\midrule
CoNLL full & 5,477 & 153 & .972 & 0.11 \\
BC5CDR full & 9,480 & 246 & .974 & 1.26 \\
WNUT full+LLM & 776 & 192 & .753 & 7.13 \\
\bottomrule
\end{tabular}
\caption{Oracle singleton saturation and Jackknife2 absolute relative
error in percent.}
\label{tab:saturation-results}
\end{table}

\begin{figure}[htbp]
    \centering
    \includegraphics[width=\columnwidth]{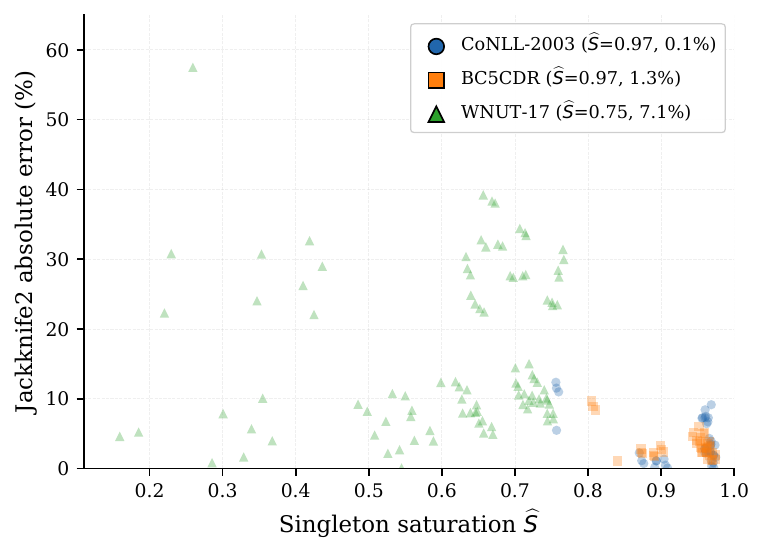}
    \caption{Singleton saturation and Jackknife2 error across
    extractor subsets containing at least three systems. Each point
    represents an oracle extractor subset. The relationship is
    descriptive and is not used to define a calibrated threshold.}
    \label{fig:saturation-regimes}
\end{figure}

Table~\ref{tab:saturation-results} reports singleton saturation for the
three full pools. Across all 183 extractor subsets with at least three
systems, the descriptive Spearman association between saturation and
Jackknife2 error is $\rho_s=-0.57$.

Figure~\ref{fig:saturation-regimes} shows the corresponding
subset-level relationship. Low saturation is frequently associated
with larger Jackknife2 error, although the relationship is not
deterministic. Structural missed mass does not appear in the observed
singleton frequency and can therefore remain undetected.

The extractor subsets overlap and are not independent replications.
The observed association therefore supports treating $\widehat{\mathcal S}$ as an empirical warning signal. It does not establish a transferable
threshold or certify the accuracy of an output-only estimate.

\subsection{Stronger LLM Robustness Check}

We add GPT-4o (model snapshots \texttt{gpt-4o-2024-05-13} and \texttt{gpt-4o-mini-2024-07-18} evaluated at temperature 0.0) as an eighth extractor alongside GPT-4o-mini on WNUT-17
\cite{openai2024gpt4o, openai2024gpt4omini}. Union coverage rises from 776 to 820 of 1,079
entity mentions. The eight-system pool still leaves 259 mentions missed by every
extractor.

Jackknife2 error changes from 7.13\% with seven systems to 8.22\% with
eight systems. The two LLMs have strongly overlapping captures.
Adding a system also changes $M$, the Jackknife2 coefficients, and the
capture-frequency distribution. The result shows that a stronger but
overlapping extractor need not improve population estimation.

\section{Synthetic Structural-Zero Experiment}

\begin{figure*}[htbp]
    \centering
    \begin{minipage}[t]{0.48\textwidth}
        \vspace{0pt}
        \centering
        \includegraphics[width=\linewidth]{theory_error_vs_rho_main.pdf}
        \caption{Mean absolute relative error as the structural-zero
        fraction $\rho$ increases. Output-only estimators cannot recover
        entity mentions with zero capture probability under every extractor.
        Sentence residual correction can observe these mentions through
        the sentence sampling frame. Results are averaged over 500
        simulation replications.}
        \label{fig:structural-zero-main}
    \end{minipage}%
    \hfill
    \begin{minipage}[t]{0.48\textwidth}
        \vspace{0pt}
        \centering
        \includegraphics[width=\linewidth]{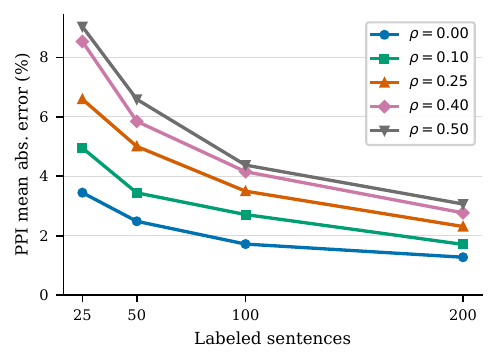}
        \caption{Sentence residual correction across audited sentence
        budgets in the structural-zero simulation. Larger samples reduce
        error by estimating the corpus residual more precisely. The
        relationship is reported as an empirical budget analysis rather
        than as a fixed annotation-cost ratio.}
        \label{fig:ppi-label-efficiency}
    \end{minipage}
\end{figure*}

\begin{table*}[htbp]
\centering
\footnotesize
\setlength{\tabcolsep}{6pt}
\renewcommand{\arraystretch}{1.08}
\begin{tabular}{@{}lrrrrrrrr@{}}
\toprule
$\rho$ & Recall & Union & Chao2 & J1 & J2 &
PPI@25 & PPI@100 & PPI@200 \\
\midrule
.00 & .923 & 7.70 & 3.91 & 1.11 & 1.61 & 3.45 & 1.72 & 1.27 \\
.10 & .831 & 16.93 & 13.48 & 8.99 & 8.51 & 4.95 & 2.71 & 1.71 \\
.20 & .738 & 26.17 & 23.10 & 19.11 & 18.68 & 6.21 & 3.07 & 2.16 \\
.30 & .646 & 35.41 & 32.74 & 29.25 & 28.90 & 7.71 & 3.81 & 2.65 \\
.40 & .554 & 44.63 & 42.34 & 39.36 & 39.05 & 8.54 & 4.15 & 2.77 \\
.50 & .462 & 53.83 & 51.90 & 49.41 & 49.14 & 9.04 & 4.38 & 3.07 \\
\bottomrule
\end{tabular}
\caption{Synthetic structural-zero experiment. Estimator columns
report mean absolute relative error in percent over 500 replications.
Recall is mean observed-union recall.}
\label{tab:simulation-results}
\end{table*}

The simulation isolates structural missed mass under controlled
conditions. Each corpus contains $N=5{,}000$ entity mentions, $M=6$
extractors, and $S=3{,}000$ sentences. We perform 500 repetitions for
each

\[
\rho\in\{0,0.05,\ldots,0.50\}.
\]

The data-generating process is as follows.
\begin{itemize}
    \item \emph{Structural zeros.} $\lfloor\rho N\rfloor$ mentions have
    capture probability zero under every extractor.
    \item \emph{Capture heterogeneity.} The remaining mentions are split
    into high- (50\%), medium- (35\%), and low-capture (15\%) classes.
    For each mention and extractor, a capture probability is drawn
    independently and uniformly from $[0.70,0.95]$, $[0.30,0.60]$, or
    $[0.05,0.20]$ according to the mention's class.
    \item \emph{Dependence.} Given these probabilities, extractors capture
    independently, $X_{im}\sim\mathrm{Bernoulli}(p_{im})$. Marginal
    positive dependence across extractors arises only through the shared
    capture class.
    \item \emph{Sentences.} Each mention is assigned to one of the $S$
    sentences uniformly at random, about 1.67 mentions per sentence.
    \item \emph{Proxy.} $G_s$ counts the mentions in sentence $s$
    captured by at least one extractor. The simulation has no false
    positives, so this proxy equals the observed union restricted to the
    sentence.
    \item \emph{Audit.} A simple random sample of $m$ sentences is drawn
    without replacement, $Y_s$ is observed on the sample, and
    $\widehat N_{\mathrm{PPI}}$ is computed as in
    Proposition~\ref{prop:ppi-supp}.
\end{itemize}
Probabilities, captures, sentence assignments, and the audit sample are
redrawn in every replication. The seed is 42. Because the proxy here
contains no false positives, the simulation isolates structural missed
mass. False-positive contamination is studied separately in
Proposition~\ref{prop:singleton-contamination} and on the real
corpora.

Figure~\ref{fig:structural-zero-main} reports the principal result.
Output-only estimators degrade as structural missed mass increases.
Sentence residual correction remains accurate because its sampling
frame contains all corpus sentences rather than only observed
predictions.

Table~\ref{tab:simulation-results} reports selected values of $\rho$.
The observed union and output-only extrapolators increasingly
underestimate the full population. Sentence residual correction
retains lower mean absolute error because it samples from the corpus.

The output-only curves approximately follow the unrecovered structural
mass after the reachable tail has been estimated. They should not be
interpreted as tracing the minimax bound $\rho/(2-\rho)$. That bound
describes the smallest worst-case relative error over two
observationally equivalent populations. A method that estimates the
reachable population but not the structural-zero population instead
has relative error $\rho$ against the full total.

Figure~\ref{fig:ppi-label-efficiency} reports the effect of the audited
sentence budget. Increasing the budget reduces mean absolute error by
improving estimation of the corpus residual. The benefit depends on
the residual variance and the finite-population correction in
Proposition~\ref{prop:ppi-supp}.

Sentence residual correction remains unbiased under the stated
sampling design, while its mean absolute error increases moderately as
sentence residuals become more heterogeneous. The experiment does not
estimate a structural fraction for any evaluated corpus. Its purpose
is to isolate a failure mode that cannot be diagnosed from nonzero
capture histories alone.

\section{Practical Estimation Results}

\subsection{Agreement Thresholds}

\begin{table*}[htbp]
\centering
\footnotesize
\setlength{\tabcolsep}{3.5pt}
\renewcommand{\arraystretch}{1.1}
\begin{tabular}{@{}lrrrrrrr@{}}
\toprule
Setting & $k=1$ & $k=2$ & $k=3$ & $k=4$ & $k=5$ & $k=6$ & $k=7$ \\
\midrule
CoNLL full
& 109.97 & 7.45 & \textbf{1.65} & 11.79 & 32.45 & 68.50 & n/a \\
CoNLL 500+LLM
& 108.65 & 14.45 & \textbf{1.73} & 5.29 & 17.70 & 43.23 & 75.38 \\
BC5CDR full
& 50.86 & 10.13 & \textbf{0.59} & 11.62 & 26.29 & 47.08 & n/a \\
BC5CDR 500+LLM
& 90.07 & 14.00 & \textbf{4.17} & 5.46 & 17.18 & 33.27 & 59.09 \\
WNUT full
& 129.75 & \textbf{33.18} & 59.31 & 80.91 & 94.53 & 99.91 & n/a \\
WNUT 500+LLM
& 153.85 & \textbf{10.96} & 38.69 & 54.78 & 77.62 & 92.77 & 99.77 \\
WNUT full+LLM
& 210.94 & \textbf{11.86} & 46.80 & 65.89 & 82.85 & 95.00 & 99.91 \\
\bottomrule
\end{tabular}
\caption{Predicted-cluster agreement-threshold sensitivity. Values are absolute
relative errors in percent. Bold values use the gold-selected
threshold and are therefore oracle diagnostics and not deployable zero-label results.}
\label{tab:threshold-results}
\end{table*}

Table~\ref{tab:threshold-results} reports the complete agreement
threshold sweep. The best threshold uses the gold population and is
included only as a sensitivity analysis. The deployable half-support rule
uses $k=3$ for six-system pools and $k=4$ for seven-system pools.

The $k=1$ results quantify the failure of raw predicted clusters.
False-positive singletons produce errors above 100\% in several
settings. As shown in Proposition~\ref{prop:singleton-contamination}, these errors are mechanically amplified by the extrapolation methods.

The half-support rule performs well on the high-support full CoNLL and
BC5CDR pools. It fails on WNUT-17 because many true mentions receive only
one or two captures. The oracle-selected threshold changes across
settings, which prevents its use as a label-free selection rule.

Population-count error does not measure the accuracy of the retained
mention set. For a thresholded prediction set, the difference between
its size and the gold population total equals the difference between
its false-positive and false-negative counts. A low count error may
therefore reflect either accurate mention recovery or offsetting
errors. We interpret agreement filtering only as a population-total
baseline and not as a method for producing a final annotated corpus.

\subsection{Design-Based Inference for $\widehat{N}$}

Table~\ref{tab:design-inference} reports the full coverage evaluation
of the PPI estimator across all 7 settings and budgets
$m \in \{25, 50, 100, 200\}$.
Across all seven settings and budgets, signed bias remains small, with
a maximum absolute value of 0.54\% of $N$. Coverage approaches the
nominal level as the sentence budget increases. At $m=200$, empirical
coverage ranges from 0.932 to 0.957 across the seven settings. Smaller
budgets exhibit moderate under-coverage in several settings because
normal residual intervals are less reliable when only a small number
of sentences is audited.
The evaluation is capped at $m=200$ to maintain realistic label
budgets and ensure the sampling fractions remain reasonably small.

\begin{table*}[htbp]
\centering
\footnotesize
\setlength{\tabcolsep}{4.5pt}
\renewcommand{\arraystretch}{1.08}
\begin{tabular}{llrrrr}
\toprule
Setting & $m$ & MAE (\%) & Bias (\%) & Cov95 & Width \\
\midrule
CoNLL full
& 25  & 2.99 & $-0.02$ & .834 & 738.8 \\
& 50  & 2.24 & $-0.08$ & .887 & 583.0 \\
& 100 & 1.57 & $+0.03$ & .942 & 430.7 \\
& 200 & 1.06 & $-0.08$ & .951 & 301.0 \\
\midrule
CoNLL 500+LLM
& 25  & 3.09 & $-0.10$ & .928 & 140.9 \\
& 50  & 2.26 & $+0.06$ & .912 & 102.9 \\
& 100 & 1.54 & $-0.04$ & .909 & 69.1 \\
& 200 & 0.90 & $+0.02$ & .942 & 43.1 \\
\midrule
BC5CDR full
& 25  & 3.84 & $+0.01$ & .935 & 1792.9 \\
& 50  & 2.84 & $+0.07$ & .941 & 1303.2 \\
& 100 & 1.91 & $+0.11$ & .951 & 938.6 \\
& 200 & 1.38 & $+0.03$ & .957 & 663.0 \\
\midrule
BC5CDR 500+LLM
& 25  & 4.30 & $-0.03$ & .948 & 207.3 \\
& 50  & 3.19 & $+0.12$ & .945 & 149.1 \\
& 100 & 2.10 & $-0.02$ & .934 & 100.5 \\
& 200 & 1.28 & $+0.09$ & .950 & 62.4 \\
\midrule
WNUT full
& 25  & 15.90 & $+0.36$ & .906 & 803.1 \\
& 50  & 11.30 & $-0.25$ & .919 & 570.1 \\
& 100 & 7.94 & $-0.36$ & .937 & 398.3 \\
& 200 & 5.06 & $+0.18$ & .934 & 272.1 \\
\midrule
WNUT 500+LLM
& 25  & 14.82 & $-0.04$ & .901 & 301.7 \\
& 50  & 10.46 & $+0.04$ & .917 & 209.5 \\
& 100 & 7.00 & $-0.21$ & .935 & 142.4 \\
& 200 & 4.25 & $+0.14$ & .932 & 88.8 \\
\midrule
WNUT full+LLM
& 25  & 16.70 & $+0.12$ & .891 & 848.5 \\
& 50  & 12.16 & $-0.03$ & .906 & 604.5 \\
& 100 & 8.39 & $-0.54$ & .919 & 420.3 \\
& 200 & 5.47 & $+0.14$ & .935 & 288.2 \\
\bottomrule
\end{tabular}
\caption{Design-based inference for the population total
$\widehat N$. The fixed proxy is the number of half-supported
predicted clusters in each sentence. MAE and signed bias are relative
to the true total. Cov95 is empirical coverage of the normal
design-based 95\% interval over 1,000 independent Monte Carlo sentence
samples, and Width is its mean width. This dedicated uncertainty run
uses independent Monte Carlo draws, so its point-error summaries need
not equal the primary baseline run in
Table~\ref{tab:practical-results} exactly. Complete-census rows for the
500-sentence subsets are omitted.}
\label{tab:design-inference}
\end{table*}

\subsection{Recall Estimation}

Table~\ref{tab:recall-estimation} presents recall estimates
$\widehat{R} = \widehat{C}_{\mathrm{PPI}} / \widehat{N}_{\mathrm{PPI}}$.
Both numerator and denominator are estimated from the same sentence
sample via residual correction; no oracle count is used. For all experiments, we use the special case $G_s^C=G_s$. 
We report the logit-transformed interval with $t_{m-1}$ critical
values as the primary confidence interval. In comparisons to the raw normal interval (omitted for space, provided in the archive), the logit transform corrects high-recall boundary under-coverage at negligible width cost.
At $m=200$, logit-$t$ recall intervals achieve empirical coverage
between 0.947 and 0.972 across all seven settings. At smaller budgets,
coverage deteriorates on near-ceiling corpora, especially CoNLL
500+LLM, because the number of missed mentions is extremely small and
the linearized residual distribution approaches the boundary. In
contrast, the intervals remain close to nominal in the lower-recall
WNUT settings even at smaller budgets. 

\begin{table*}[htbp]
\centering
\small
\setlength{\tabcolsep}{5pt}
\begin{tabular}{lrrrrrr}
\toprule
Setting
& $R_{\mathrm{true}}$
& Mean $\widehat R$
& MAE
& Bias
& Cov95
& Width \\
\midrule
CoNLL full
& .9697 & .9704 & .0081 & $-.0007$ & .960 & .0410 \\
CoNLL 500+LLM
& .9908 & .9908 & .0031 & $.0000$ & .972 & .0158 \\
BC5CDR full
& .9665 & .9673 & .0074 & $-.0008$ & .960 & .0375 \\
BC5CDR 500+LLM
& .9732 & .9733 & .0051 & $-.0001$ & .954 & .0255 \\
WNUT full
& .6089 & .6067 & .0287 & $+.0022$ & .959 & .1405 \\
WNUT 500+LLM
& .7366 & .7382 & .0235 & $-.0016$ & .951 & .1155 \\
WNUT full+LLM
& .7192 & .7174 & .0287 & $+.0018$ & .947 & .1390 \\
\bottomrule
\end{tabular}
\caption{Pooled-recall inference with $m=200$ exhaustively annotated
sentences. Both the captured total $\widehat C$ and mention total
$\widehat N$ are estimated from the same sentence sample, and
$\widehat R=\widehat C/\widehat N$; no oracle numerator is used. MAE
and Bias summarize draw-level recall error over 1,000 Monte Carlo
samples. Cov95 and Width are empirical coverage and mean width of the
logit-$t$ design-based interval.}
\label{tab:recall-estimation}
\end{table*}

\subsection{Power-Tuned PPI++}

Prediction-powered inference can be power-tuned (PPI++)
\cite{angelopoulos2023ppiplus} by introducing a tuning parameter
$\lambda$.
Define the estimator:
\[
\widehat N(\lambda) = \lambda \sum_{s=1}^{S} G_s
  + \frac{S}{m}\sum_{s\in A}(Y_s - \lambda G_s).
\]
This estimator remains unbiased for any fixed $\lambda$.
Variance is minimized at
$\lambda^* = \operatorname{Cov}(Y,G)/\operatorname{Var}(G)$,
yielding a variance reduction factor of $1 - \rho_{YG}^2$.
Exact design-unbiasedness holds for a coefficient fixed independently
of the audited outcomes. When $\lambda$ is estimated from the same
sample, the resulting plug-in PPI++ estimator need not be exactly
design-unbiased in finite samples. We therefore report it as a
variance-tuning sensitivity analysis rather than as the primary
design-unbiased estimator.

Table~\ref{tab:ppi-tuned} compares standard PPI ($\lambda=1$)
and PPI++ using the plug-in estimate $\widehat{\lambda}$.
With the half-support cluster proxy, the estimated
variance-tuning coefficient is generally close to one, so PPI++ closely
tracks standard PPI. At $m=200$, the two estimators differ by at most
0.02 percentage points of population-total MAE across the seven
settings. PPI++ is therefore included as a sensitivity analysis rather
than as an empirical improvement over the fixed-coefficient estimator.
Its plug-in intervals also omit uncertainty from estimating
$\widehat\lambda$. Power tuning matters when the proxy is poor;
Section~\ref{sec:proxy-sensitivity} shows that it repairs proxies under
which plain PPI loses to unassisted sampling.

\begin{table*}[htbp]
\centering
\footnotesize
\setlength{\tabcolsep}{4.5pt}
\renewcommand{\arraystretch}{1.08}
\begin{tabular}{@{}llrrrr@{}}
\toprule
\textbf{Setting} & $m$ & \textbf{PPI MAE (\%)} & \textbf{PPI++ MAE (\%)}
  & \textbf{PPI Cov95} & \textbf{PPI++ Cov95} \\
\midrule
CoNLL full      & 25  &  2.99 &  2.99 & 0.834 & 0.825 \\
                & 200 &  1.06 &  1.06 & 0.951 & 0.949 \\
\midrule
CoNLL 500+LLM   & 25  &  3.09 &  3.18 & 0.928 & 0.902 \\
                & 200 &  0.90 &  0.91 & 0.942 & 0.938 \\
\midrule
BC5CDR full     & 25  &  3.84 &  3.75 & 0.935 & 0.916 \\
                & 200 &  1.38 &  1.38 & 0.957 & 0.957 \\
\midrule
BC5CDR 500+LLM  & 25  &  4.30 &  3.93 & 0.948 & 0.917 \\
                & 200 &  1.28 &  1.27 & 0.950 & 0.948 \\
\midrule
WNUT full       & 25  & 15.90 & 14.88 & 0.906 & 0.834 \\
                & 200 &  5.06 &  5.07 & 0.934 & 0.925 \\
\midrule
WNUT 500+LLM    & 25  & 14.82 & 13.56 & 0.901 & 0.830 \\
                & 200 &  4.25 &  4.27 & 0.932 & 0.929 \\
\midrule
WNUT full+LLM   & 25  & 16.70 & 15.42 & 0.891 & 0.840 \\
                & 200 &  5.47 &  5.49 & 0.935 & 0.930 \\
\bottomrule
\end{tabular}
\caption{PPI and PPI++ at selected sample sizes. PPI++ provides nearly
identical performance to standard PPI at the larger budget, but
under-covers at $m=25$ because the plug-in $\widehat\lambda$ introduces
additional uncertainty that is not included in the interval.}
\label{tab:ppi-tuned}
\end{table*}

\subsection{CoNLL++ Robustness}

To assess label-quality sensitivity, we replicate the CoNLL-2003
oracle analysis on the corrected CoNLL++ dataset
\cite{wang2019crossweigh, reiss2020identifying}. At the sentence level, the corrected reference changes annotations in 5.38\% of test sentences.
Table~\ref{tab:conll-robustness} reports the comparison.
At the mention level, the gold set changes by 338 annotations: 142 removed and 196 added,
yielding a net increase of 54 mentions (+1.0\%).
Jackknife2 error improves from 0.11\% to 0.07\%, and the saturation
index rises from 0.972 to 0.974.

Notably, 534 extractor predictions previously scored as false
positives on the original benchmark are validated by CoNLL++ as
true mentions (BERT 114, BERT-CRF 112, CRF 81, gazetteer 43,
RoBERTa 133, spaCy 51).
Under the corrected reference, these predictions correspond to mentions
omitted from the original annotations. This result shows that benchmark
incompleteness can affect the apparent false-positive population.
This label-quality check runs where a corrected reference exists
(CoNLL-2003); for BC5CDR and WNUT-17, the estimand is defined
relative to the adopted benchmark guidelines.

\begin{table*}[htbp]
\centering
\footnotesize
\setlength{\tabcolsep}{4pt}
\renewcommand{\arraystretch}{1.08}
\begin{tabular}{@{}lrrrrrrrr@{}}
\toprule
\textbf{Dataset} & $N$ & $n$ & \textbf{Recall} & $f_1$ & $f_2$
  & \textbf{J2} & \textbf{J2 Err.} & $\widehat{\mathcal{S}}$ \\
\midrule
CoNLL     & 5{,}648 & 5{,}477 & 0.970 & 153 & 121 & 5{,}642 & 0.11\% & 0.972 \\
CoNLL++   & 5{,}702 & 5{,}549 & 0.973 & 143 & 123 & 5{,}698 & 0.07\% & 0.974 \\
\midrule
\multicolumn{9}{@{}l}{\textit{Gold set comparison:} 5{,}506 shared; 142 only original; 196 only CoNLL++} \\
\multicolumn{9}{@{}l}{\textit{Validated FPs:} 534 total (BERT 114, BERT-CRF 112, CRF 81, Gaz.\ 43, RoBERTa 133, spaCy 51)} \\
\bottomrule
\end{tabular}
\caption{Robustness check: original CoNLL-2003 vs.\ CoNLL++
  corrected annotations. J2 error improves on the corrected benchmark.
  534 extractor predictions scored as false positives on the original
  are validated by CoNLL++.}
\label{tab:conll-robustness}
\end{table*}

\subsection{Limited-Label Estimation}

\begin{table*}[htbp]
\centering
\footnotesize
\setlength{\tabcolsep}{4.5pt}
\renewcommand{\arraystretch}{1.08}
\begin{tabular}{@{}lccccc@{}}
\toprule
Setting & Half-support & Cluster J2@1000 & PPI@200 & PPI@500 &
Random@200 \\
\midrule
CoNLL full
& 1.65
& 1.61 [1.53, 1.68]
& 1.14 [1.08, 1.19]
& 0.68 [0.65, 0.71]
& 5.48 [5.22, 5.75] \\
CoNLL 500+LLM
& 5.29
& 0.99 [0.94, 1.03]
& 0.87 [0.83, 0.91]
& full
& 5.47 [5.22, 5.72] \\
BC5CDR full
& 0.59
& 1.80 [1.72, 1.88]
& 1.43 [1.36, 1.49]
& 0.83 [0.79, 0.87]
& 4.51 [4.30, 4.72] \\
BC5CDR 500+LLM
& 5.46
& 1.41 [1.35, 1.48]
& 1.27 [1.21, 1.33]
& full
& 3.81 [3.63, 4.00] \\
WNUT full
& 59.31
& 23.56 [23.36, 23.77]
& 5.06 [4.83, 5.30]
& 2.83 [2.69, 2.96]
& 6.25 [5.95, 6.55] \\
WNUT 500+LLM
& 54.78
& 9.51 [9.43, 9.60]
& 4.31 [4.10, 4.52]
& full
& 5.34 [5.10, 5.59] \\
WNUT full+LLM
& 65.89
& 7.62 [7.35, 7.90]
& 5.28 [5.03, 5.53]
& 3.02 [2.88, 3.17]
& 6.25 [5.95, 6.55] \\
\bottomrule
\end{tabular}
\caption{Practical estimation results. Values are mean absolute
relative errors in percent. Brackets give 95\% Monte Carlo confidence
intervals for the reported mean. Full denotes complete annotation of
a 500-sentence subset.}
\label{tab:practical-results}
\end{table*}

Table~\ref{tab:practical-results} reports practical estimates for all
seven settings. Cluster-adjusted Jackknife2 uses 1,000 labeled
predicted clusters. Sentence estimators use exhaustive annotations
within the sampled sentences.

PPI@200 has lower error than cluster-adjusted Jackknife2 with 1,000
cluster labels in all seven settings. It also has lower error than
unassisted random sentence sampling in every evaluated setting.
These results indicate that the extractor-derived proxy can improve
the precision of representative sentence auditing.

The label units differ between the cluster and sentence procedures.
A cluster label verifies one predicted candidate, while a sentence
label requires exhaustive annotation of a complete sentence.
Section~\ref{sec:cost} therefore compares the two at equal effort,
counted in span decisions.

The relative advantage of sentence auditing is largest in the WNUT-17
settings. Cluster adjustment can correct false-positive contamination
among predicted clusters but cannot discover mentions that do not
appear in the prediction universe. Sentence auditing operates on the
corpus sampling frame and can therefore estimate this residual mass.

\subsection{False Positives by Agreement}

\begin{table}[htbp]
\centering
\footnotesize
\setlength{\tabcolsep}{8pt}
\renewcommand{\arraystretch}{1.08}
\begin{tabular}{@{}cr@{}}
\toprule
Agreement count & False-positive rate \\
\midrule
1 & 97.7 \\
2 & 79.8 \\
3 & 46.4 \\
4 & 26.3 \\
5 & 9.3 \\
6 & 3.8 \\
7 & 1.5 \\
\bottomrule
\end{tabular}
\caption{Predicted-cluster false-positive rates for BC5CDR 500+LLM.
Values are percentages.}
\label{tab:false-positive-results}
\end{table}

Table~\ref{tab:false-positive-results} reports predicted-cluster
false-positive rates for BC5CDR 500+LLM. Single-system clusters are
predominantly false, while high-agreement clusters are usually true.

This pattern explains both the failure of raw clusters and the value
of agreement information. Hard thresholds nevertheless trade false
positives against genuine low-support mentions. Cluster adjustment
softens this trade-off by estimating the proportion of true clusters
within each agreement stratum, but it remains restricted to observed
predictions.

\section{Additional Analyses}
\label{sec:additional}

Unless stated otherwise, these analyses use 1,000 or 2,000 Monte Carlo
draws with seed 42, report absolute relative error in percent of the true
total, and use the half-support proxy. Each comes from an independent
Monte Carlo run, so point errors can differ from
Table~\ref{tab:practical-results} in the second decimal.

\subsection{Low-Coverage CrossNER Pools}
\label{sec:crossner}

\begin{table*}[htbp]
\centering
\scriptsize
\setlength{\tabcolsep}{3.2pt}
\renewcommand{\arraystretch}{1.08}
\begin{tabular}{@{}lrrcccrrrrrrcc@{}}
\toprule
Domain & Sent. & $N$ & $R_{\mathrm{pool}}$ & $\widehat{\mathcal S}$ & Oracle J2
& Half & Raw J2 & C-J2@1k & Rand.@200 & PPI@100 & PPI@200 & Cov95 & Recall err / Cov95 \\
\midrule
\multicolumn{14}{@{}l}{\emph{Full training data}} \\
AI & 431 & 1{,}809 & .786 & .802 & 3.9 & 30.5 & 399 & 4.9 & 2.7 & 2.6 & 1.5 & .954 & 1.01 / .947 \\
Literature & 416 & 2{,}266 & .828 & .842 & 3.2 & 21.9 & 402 & 4.4 & 1.9 & 1.9 & 1.1 & .962 & 0.93 / .952 \\
Music & 465 & 3{,}336 & .849 & .879 & 3.9 & 18.2 & 382 & 4.7 & 1.9 & 1.6 & 1.0 & .932 & 0.70 / .959 \\
Politics & 651 & 4{,}209 & .885 & .841 & 6.5 & 11.1 & 387 & 6.8 & 2.1 & 1.5 & 0.9 & .943 & 0.84 / .947 \\
Science & 543 & 3{,}089 & .829 & .873 & 5.8 & 19.1 & 353 & 6.0 & 2.5 & 2.2 & 1.5 & .930 & 1.42 / .907 \\
\midrule
\multicolumn{14}{@{}l}{\emph{50 training sentences}} \\
AI & 431 & 1{,}809 & .629 & .773 & 21.4 & 39.6 & 434 & 21.2 & 2.8 & 3.0 & 1.7 & .960 & 1.44 / .935 \\
Literature & 416 & 2{,}266 & .737 & .765 & 6.0 & 37.5 & 484 & 6.7 & 2.0 & 2.3 & 1.3 & .952 & 1.00 / .941 \\
Music & 465 & 3{,}336 & .777 & .826 & 7.3 & 28.2 & 459 & 7.5 & 2.0 & 2.1 & 1.3 & .935 & 0.96 / .953 \\
Politics & 651 & 4{,}209 & .771 & .726 & 4.3 & 29.0 & 514 & 6.0 & 2.1 & 2.7 & 1.7 & .948 & 1.18 / .945 \\
Science & 543 & 3{,}089 & .640 & .780 & 20.8 & 38.1 & 455 & 20.4 & 2.5 & 2.9 & 1.8 & .944 & 1.88 / .940 \\
\bottomrule
\end{tabular}
\caption{CrossNER pools. $\widehat{\mathcal S}$ and Oracle J2 use gold
mention units. Half is the half-support rule, Raw J2 applies Jackknife2
to unlabeled predicted clusters, and C-J2@1k is cluster-adjusted
Jackknife2 with 1,000 labeled clusters. Cov95 is the coverage of the
design-based interval for $N$ at $m=200$. The last column gives recall
error in percentage points and coverage of the logit-scale recall
interval at $m=200$.}
\label{tab:crossner-full}
\end{table*}

Table~\ref{tab:crossner-full} reports the ten CrossNER pools. With full
training data, pooled recall is 0.79--0.89, between WNUT-17 and the
high-support corpora. Training on 50 sentences lowers it to 0.63--0.78,
the WNUT-17 level, in the same corpora. Output-only and cluster-frame
methods then degrade, with cluster-adjusted Jackknife2 moving from
4.4--6.8\% to 6.0--21.2\% error. The audit moves only from 0.9--1.5\% to
1.3--1.8\% at $m=200$, and its intervals for $N$ and recall cover at
0.91--0.96. On AI and science, cluster labels err 20--21\% while the
audit stays below 2\%, reproducing the WNUT-17 pattern.

The test sets are small, so $m=200$ samples 31--48\% of each corpus and
the finite-population correction is substantial. At $m=100$
(15--24\% of each corpus) the audit errs 1.5--3.0\%, still below
cluster labels in every pool. Because every CrossNER sentence receives a
prediction, these corpora have no no-prediction stratum, and they are
not used for the targeted-design analysis below.

\subsection{Stratified and Targeted Sampling Designs}
\label{sec:designs}

\begin{table*}[htbp]
\centering
\footnotesize
\setlength{\tabcolsep}{4.5pt}
\renewcommand{\arraystretch}{1.08}
\begin{tabular}{@{}lcccccr@{}}
\toprule
Setting & Random & SRS PPI & Strat.\ prop. & Strat.\ Neyman & Targeted & Targeted bias \\
\midrule
CoNLL full & 5.54 (.948) & 1.14 (.932) & 1.10 (.941) & 1.19 (.938) & 0.86 (.947) & +0.2 \\
CoNLL 500+LLM & 5.59 (.919) & 0.90 (.942) & 0.89 (.945) & 1.08 (.944) & 0.72 (.948) & 0.0 \\
BC5CDR full & 4.46 (.949) & 1.42 (.948) & 1.38 (.949) & 1.35 (.944) & 1.42 (.794) & +1.3 \\
BC5CDR 500+LLM & 3.77 (.945) & 1.28 (.946) & 1.24 (.951) & 1.23 (.950) & 0.91 (.918) & +0.5 \\
WNUT full & 6.43 (.940) & 5.23 (.933) & 4.87 (.950) & 4.99 (.949) & 6.14 (.722) & -5.8 \\
WNUT 500+LLM & 4.89 (.942) & 4.16 (.947) & 4.01 (.935) & 3.50 (.943) & 2.98 (.928) & -0.2 \\
WNUT full+LLM & 6.49 (.951) & 5.47 (.938) & 5.30 (.931) & 4.82 (.949) & 4.60 (.931) & -1.5 \\
\bottomrule
\end{tabular}
\caption{Sampling designs at $m=200$. Cells give mean absolute relative
error in percent with 95\% interval coverage in parentheses. Targeted
bias is the fixed design bias in percent of $N$, equal to the residual
mass outside the targeted frame.}
\label{tab:designs}
\end{table*}

All designs use the same budget and the same extractor signals, so they
are deployable. Sentences fall into four strata: no prediction,
disagreement only (at least one prediction but no half-supported
cluster), one half-supported cluster, and two or more. The stratified
designs estimate the residual total within each stratum and sum, which
is stratified PPI \cite{fisch2024stratified}. Allocation is proportional
or Neyman-style using the spread of cluster counts, and every stratum
keeps a nonzero sample, so both remain design-unbiased. The targeted
design places the whole budget on sentences with at least one
sub-threshold cluster and scales to that frame. It never samples the
remaining sentences.

Table~\ref{tab:designs} shows the trade-off. Targeting buys precision by
dropping low-variance sentences, and it has the lowest error wherever
the residual outside its frame happens to be near zero. Its bias equals
that outside residual, which extractor outputs cannot reveal
(Proposition~\ref{prop:nonident-supp}). On WNUT full the bias is
$-5.8\%$ and interval coverage falls to 0.72; on BC5CDR full the bias is
$+1.3\%$ with coverage 0.79. The bias does not shrink with the budget.
The stratified designs keep coverage at 0.93--0.95 in every setting and
reduce error on the three WNUT-17 pools by 7--16\% relative to SRS PPI.
Under high support they are roughly neutral.

\subsection{Residual Variance by Stratum}
\label{sec:residual-strata}

\begin{table}[htbp]
\centering
\scriptsize
\setlength{\tabcolsep}{3pt}
\renewcommand{\arraystretch}{1.08}
\begin{tabular}{@{}lcccc@{}}
\toprule
Setting & No pred. & Disagree & Half $=1$ & Half $\ge2$ \\
\midrule
CoNLL full & 10 / 1 & 11 / 19 & 37 / 37 & 42 / 43 \\
CoNLL 500+LLM & 7 / 0 & 12 / 27 & 35 / 40 & 46 / 32 \\
BC5CDR full & 11 / 2 & 6 / 7 & 23 / 18 & 60 / 74 \\
BC5CDR 500+LLM & 11 / 1 & 14 / 17 & 21 / 15 & 55 / 66 \\
WNUT full & 28 / 12 & 46 / 57 & 20 / 23 & 6 / 9 \\
WNUT 500+LLM & 19 / 6 & 49 / 69 & 26 / 13 & 5 / 12 \\
WNUT full+LLM & 18 / 7 & 59 / 74 & 19 / 13 & 4 / 6 \\
\bottomrule
\end{tabular}
\caption{Share of sentences / share of the residual sum of squares of
$Y_s-G_s$, in percent, by extractor-signal stratum.}
\label{tab:residual-strata}
\end{table}

Proposition~\ref{prop:ppi-supp} makes the residual variance of
$Y_s-G_s$ the quantity that controls audit precision.
Table~\ref{tab:residual-strata} decomposes it by stratum. On the three
WNUT-17 pools, disagreement-only sentences hold 57--74\% of the residual
sum of squares while making up 46--59\% of sentences, so the proxy is
least informative exactly where extractors disagree. This is why
stratifying on disagreement helps under weak support. On CoNLL-2003 and
BC5CDR the residual variance sits mostly in the proxy strata, and
disagreement-only sentences hold 7--27\%. No-prediction sentences hold at
most 12\% in every setting, so sampling them at a lower but nonzero rate
costs little.

\subsection{Annotation Cost at Equal Effort}
\label{sec:cost}

\begin{table}[htbp]
\centering
\scriptsize
\setlength{\tabcolsep}{3pt}
\renewcommand{\arraystretch}{1.05}
\begin{tabular}{@{}lrrrrrr@{}}
\toprule
Setting & $m$ & Decisions & PPI & Random & C-J2 equal & C-J2@1k \\
\midrule
CoNLL full & 25 & 87 & 3.13 & 15.68 & 5.73 & 1.65 \\
 & 50 & 174 & 2.22 & 11.63 & 4.03 & 1.65 \\
 & 100 & 348 & 1.51 & 7.98 & 2.77 & 1.65 \\
 & 200 & 697 & 1.06 & 5.80 & 1.99 & 1.65 \\
\midrule
BC5CDR full & 25 & 79 & 3.80 & 12.34 & 5.12 & 1.78 \\
 & 50 & 158 & 2.78 & 8.95 & 3.76 & 1.78 \\
 & 100 & 315 & 1.97 & 6.37 & 2.82 & 1.78 \\
 & 200 & 631 & 1.39 & 4.30 & 2.15 & 1.78 \\
\midrule
WNUT full & 25 & 56 & 15.31 & 19.17 & 25.47 & 23.40 \\
 & 50 & 113 & 11.12 & 13.33 & 23.82 & 23.40 \\
 & 100 & 225 & 7.51 & 9.89 & 23.75 & 23.40 \\
 & 200 & 451 & 5.11 & 6.57 & 23.73 & 23.40 \\
\midrule
WNUT full+LLM & 25 & 71 & 16.22 & 19.97 & 18.80 & 7.39 \\
 & 50 & 142 & 11.24 & 13.56 & 13.83 & 7.39 \\
 & 100 & 284 & 8.09 & 9.99 & 10.38 & 7.39 \\
 & 200 & 568 & 5.53 & 6.60 & 8.44 & 7.39 \\
\bottomrule
\end{tabular}
\caption{Equal-effort comparison. Decisions is the expected number of
span decisions for an $m$-sentence audit in correction mode. C-J2 equal
gives cluster-adjusted Jackknife2 with the same number of cluster
labels. Errors are in percent.}
\label{tab:cost}
\end{table}

We count effort in span decisions. In correction mode an annotator
verifies each predicted cluster highlighted in a sampled sentence and
then adds the mentions that no system proposed. An $m$-sentence audit
therefore costs its predicted clusters plus its missed mentions, and
cluster-adjusted Jackknife2 receives exactly that many cluster labels.
Table~\ref{tab:cost} shows that the audit is more accurate in all 16
setting--budget pairs. On WNUT full, cluster labeling errs 23--25\% at
every budget because it never sees mentions outside the prediction
universe, while the audit improves from 15.3\% at 25 sentences
(56 decisions) to 5.1\% at 200 (451 decisions). Twenty-five sentences
already beat 1,000 cluster labels, so cluster labeling would be the
better buy only if one sentence cost more than 40 cluster labels.

Adding a missed mention is slower than verifying a highlighted one, but
additions are a minority of decisions, 66 of 451 on WNUT full and 10 of
697 on CoNLL full. Because cluster-label error on WNUT-17 does not fall
with the budget, weighting additions several times more heavily does
not reverse the comparison.

\subsection{Proxy Sensitivity and PPI++}
\label{sec:proxy-sensitivity}

\begin{table*}[htbp]
\centering
\footnotesize
\setlength{\tabcolsep}{4.5pt}
\renewcommand{\arraystretch}{1.08}
\begin{tabular}{@{}lcccccccc@{}}
\toprule
& \multicolumn{4}{c}{Half-support proxy} & & \multicolumn{2}{c}{All clusters ($r\ge1$)} & \\
\cmidrule(lr){2-5}\cmidrule(lr){7-8}
Setting & Proxy & corr$(Y,G)$ & PPI & PPI++ & Best fixed PPI & PPI & PPI++ & Random \\
\midrule
CoNLL full & $r\ge3$ & 0.98 & 1.11 & 1.10 & 1.11 ($r\ge3$) & 7.26 & 3.38 & 5.70 \\
CoNLL 500+LLM & $r\ge4$ & 0.99 & 0.89 & 0.90 & 0.81 ($r\ge3$) & 5.31 & 3.16 & 5.45 \\
BC5CDR full & $r\ge3$ & 0.95 & 1.38 & 1.36 & 1.38 ($r\ge3$) & 3.71 & 2.43 & 4.59 \\
BC5CDR 500+LLM & $r\ge4$ & 0.95 & 1.28 & 1.26 & 1.21 ($r\ge3$) & 4.11 & 2.34 & 3.82 \\
WNUT full & $r\ge3$ & 0.61 & 5.03 & 5.05 & 4.53 ($r\ge2$) & 9.44 & 4.64 & 6.46 \\
WNUT 500+LLM & $r\ge4$ & 0.59 & 4.26 & 4.27 & 3.49 ($r\ge2$) & 8.32 & 3.51 & 5.13 \\
WNUT full+LLM & $r\ge4$ & 0.54 & 5.36 & 5.35 & 4.77 ($r\ge2$) & 12.52 & 4.91 & 6.38 \\
\bottomrule
\end{tabular}
\caption{Proxy sensitivity at $m=200$. The proxy counts clusters with
agreement at least $r$; best fixed PPI is the lowest error over all
thresholds. PPI++ uses $\widehat\lambda$ clipped to $[0,1]$. Errors are
mean absolute relative errors in percent.}
\label{tab:proxy-sensitivity}
\end{table*}

Table~\ref{tab:proxy-sensitivity} varies the proxy from all clusters to
near-unanimous clusters. The half-support proxy is the best fixed choice
under high support, where its correlation with $Y_s$ is 0.95--0.99.
Under weak support the correlation falls to 0.54--0.61, a looser
threshold ($r\ge2$) is better, and the gain of PPI over random sampling
shrinks from about fivefold to 16--22\%. A poor proxy can make plain PPI
worse than random sampling. With all clusters as the proxy, which are
mostly false positives, WNUT full+LLM reaches 12.5\% against 6.4\%.
Unbiasedness is unaffected, but mean absolute error is not.

PPI++ with $\widehat\lambda$ clipped to $[0,1]$ guards against this. Over
every setting and proxy it is never worse than random sampling by more
than 0.01 percentage points, and it repairs the all-cluster proxy on
WNUT full+LLM from 12.5\% to 4.9\%. With the half-support proxy it
matches plain PPI, consistent with Table~\ref{tab:ppi-tuned}.

\subsection{Singleton Saturation in Deployment and the Pilot Test}
\label{sec:pilot}

\begin{table}[htbp]
\centering
\footnotesize
\setlength{\tabcolsep}{5pt}
\renewcommand{\arraystretch}{1.08}
\begin{tabular}{@{}lcc@{}}
\toprule
Setting & $\widehat{\mathcal S}$ on clusters & False singletons (\%) \\
\midrule
CoNLL full & .512 & 97.4 \\
CoNLL 500+LLM & .549 & 98.4 \\
BC5CDR full & .730 & 93.8 \\
BC5CDR 500+LLM & .600 & 97.7 \\
WNUT full & .291 & 91.0 \\
WNUT 500+LLM & .351 & 91.4 \\
WNUT full+LLM & .283 & 92.0 \\
\bottomrule
\end{tabular}
\caption{Deployable singleton saturation computed on raw predicted
clusters, and the share of singleton clusters that are false positives.
The oracle values on gold units are 0.97 for CoNLL-2003 and BC5CDR and
0.75 for WNUT-17.}
\label{tab:sat-deployable}
\end{table}

\begin{table}[htbp]
\centering
\footnotesize
\setlength{\tabcolsep}{3.5pt}
\renewcommand{\arraystretch}{1.08}
\begin{tabular}{@{}rlccccc@{}}
\toprule
Target & Held out & Threshold & Above & Within & Max err. & Below \\
\midrule
5 & CoNLL & .961 & 22 & .773 & 9.14 & 20 \\
5 & BC5CDR & .969 & 4 & 1.000 & 2.23 & 38 \\
5 & WNUT & .969 & 0 & -- & -- & 99 \\
10 & CoNLL & .805 & 38 & 1.000 & 9.14 & 4 \\
10 & BC5CDR & .870 & 38 & 1.000 & 6.03 & 4 \\
10 & WNUT & .805 & 0 & -- & -- & 99 \\
\bottomrule
\end{tabular}
\caption{Leave-one-domain-out transfer of a saturation threshold over the
183 oracle subsets. The threshold is the smallest $\widehat{\mathcal S}$
above which every subset of the two training domains keeps Jackknife2
error within the target (percent). Above and Below count held-out subsets
on each side; Within is the fraction above the threshold that meets the
target, and Max err.\ is their largest error.}
\label{tab:sat-transfer}
\end{table}

\begin{table*}[htbp]
\centering
\footnotesize
\setlength{\tabcolsep}{5pt}
\renewcommand{\arraystretch}{1.08}
\begin{tabular}{@{}lrrrrrrr@{}}
\toprule
& & \multicolumn{3}{c}{Pilot $m=50$} & \multicolumn{3}{c}{Pilot $m=100$} \\
\cmidrule(lr){3-5}\cmidrule(lr){6-8}
Setting & Half-support err. & Kept (\%) & Rule MAE & Audit MAE & Kept (\%) & Rule MAE & Audit MAE \\
\midrule
CoNLL full & 1.65 & 94.5 & 1.86 & 2.33 & 90.7 & 1.79 & 1.54 \\
CoNLL 500+LLM & 5.29 & 51.0 & 3.79 & 2.22 & 13.6 & 1.84 & 1.50 \\
BC5CDR full & 0.59 & 93.7 & 1.02 & 2.84 & 93.2 & 0.90 & 1.95 \\
BC5CDR 500+LLM & 5.46 & 64.1 & 4.85 & 3.14 & 42.5 & 3.40 & 2.07 \\
WNUT full & 59.31 & 0.0 & 11.34 & 11.34 & 0.0 & 7.67 & 7.67 \\
WNUT 500+LLM & 54.78 & 0.0 & 10.27 & 10.27 & 0.0 & 6.88 & 6.88 \\
WNUT full+LLM & 65.89 & 0.0 & 11.34 & 11.34 & 0.0 & 8.05 & 8.05 \\
\bottomrule
\end{tabular}
\caption{Pilot test. The zero-label half-support estimate is kept when it
falls inside the pilot's 95\% design-based interval, and the audit
estimate is used otherwise. Kept is the percentage of draws in which the
zero-label estimate is kept. Rule MAE is the error of this procedure and
Audit MAE the error of always using the pilot audit. Raw-cluster
Jackknife2 (107--540\% error) is rejected in every draw in every
setting.}
\label{tab:pilot}
\end{table*}

On gold units, singleton saturation separates the support regimes
(Figure~\ref{fig:saturation-regimes}). In deployment, however, it must be
computed on predicted clusters, where 91--98\% of singleton clusters are
false positives (Table~\ref{tab:sat-deployable}). Deployable
$\widehat{\mathcal S}$ falls to 0.51--0.73 on CoNLL-2003 and BC5CDR and to
0.28--0.35 on WNUT-17. The ordering of domains survives, but thresholds
learned on gold units do not carry over.

Even on gold units a threshold transfers only at a loose tolerance
(Table~\ref{tab:sat-transfer}). A threshold that keeps Jackknife2 error
within 10\% on two domains (0.81--0.87) holds on every held-out subset
above it. At 5\%, the threshold learned without CoNLL-2003 admits held-out
CoNLL subsets of which only 77\% meet the target, with errors up to 9.1\%.
Saturation also cannot see structural zeros
(Proposition~\ref{prop:nonident-supp}). We therefore treat it only as a
warning.

The pilot test replaces a fixed cutoff with a design-based check. It
annotates a uniform sample of 50 sentences and keeps the zero-label
estimate only if it lies inside the pilot's 95\% interval
(Table~\ref{tab:pilot}). The test never keeps a failing estimate. Every
WNUT-17 half-support estimate and every raw-cluster Jackknife2 estimate is
rejected in all draws. It keeps the accurate half-support estimates on
CoNLL full and BC5CDR full in 94--95\% of draws and then beats the
50-sentence audit alone. When the zero-label error is moderate, about
5\% on the 500+LLM subsets, a 50-sentence pilot keeps it in 51--64\% of
draws, and 100 sentences are needed to reject it reliably on CoNLL. This
is the limit of a small pilot.

\subsection{Seed, Checkpoint, and Pool-Composition Stability}
\label{sec:stability}

\begin{table*}[htbp]
\centering
\footnotesize
\setlength{\tabcolsep}{5pt}
\renewcommand{\arraystretch}{1.05}
\begin{tabular}{@{}llrrrcrrr@{}}
\toprule
Pool & Run & $n$ & $f_1$ & $f_2$ & $\widehat{\mathcal S}$ & J2 err. & Half-support err. & PPI@200 \\
\midrule
WNUT full & Original (seed 42) & 657 & 159 & 131 & .758 & 23.48 & 59.31 & 5.06 \\
 & Seed 1 & 645 & 150 & 137 & .767 & 26.14 & 59.13 & 5.20 \\
 & Seed 2 & 660 & 149 & 142 & .774 & 25.14 & 57.74 & 5.32 \\
 & Seed 3 & 629 & 154 & 108 & .755 & 25.63 & 58.39 & 5.18 \\
 & Seed 4 & 639 & 152 & 117 & .762 & 25.43 & 57.92 & 5.05 \\
 & Twitter-RoBERTa swap & 689 & 114 & 139 & .835 & 27.17 & 50.32 & 5.04 \\
\midrule
WNUT full+LLM & Original (seed 42) & 776 & 192 & 127 & .753 & 7.13 & 65.89 & 5.85 \\
 & Seed 1 & 769 & 192 & 128 & .750 & 7.83 & 65.34 & 5.42 \\
 & Seed 2 & 778 & 190 & 124 & .756 & 7.07 & 64.50 & 5.46 \\
 & Seed 3 & 759 & 197 & 122 & .740 & 7.70 & 64.87 & 5.40 \\
 & Seed 4 & 767 & 200 & 117 & .739 & 6.24 & 64.23 & 5.09 \\
 & Twitter-RoBERTa swap & 787 & 158 & 103 & .799 & 9.73 & 58.39 & 5.28 \\
\midrule
CoNLL full & Original (seed 42) & 5{,}477 & 153 & 121 & .972 & 0.11 & 1.65 & 1.09 \\
 & Seed 1 & 5{,}474 & 146 & 136 & .973 & 0.49 & 1.54 & 1.11 \\
 & Seed 2 & 5{,}474 & 152 & 136 & .972 & 0.33 & 1.75 & 1.15 \\
 & DistilRoBERTa swap & 5{,}473 & 165 & 132 & .970 & 0.04 & 2.07 & 1.19 \\
\bottomrule
\end{tabular}
\caption{Seed and checkpoint stability. The transformer extractors are
retrained with new seeds; the gazetteer, CRF, spaCy, and temperature-0
LLM extractors are deterministic and reused. The swaps replace the
domain-specific transformer with \texttt{twitter-roberta-base-2022-154m}
on WNUT-17 and DistilRoBERTa on CoNLL-2003. Errors are in percent;
PPI@200 comes from an independent Monte Carlo run.}
\label{tab:seeds}
\end{table*}

\begin{table}[htbp]
\centering
\footnotesize
\setlength{\tabcolsep}{4pt}
\renewcommand{\arraystretch}{1.08}
\begin{tabular}{@{}lcccc@{}}
\toprule
& \multicolumn{2}{c}{Full pool} & \multicolumn{2}{c}{Leave one out} \\
\cmidrule(lr){2-3}\cmidrule(l){4-5}
Pool & $\widehat{\mathcal S}$ & J2 err. & $\widehat{\mathcal S}$ & J2 err. \\
\midrule
CoNLL full (6) & .972 & 0.11 & .965--.975 & 0.32--2.36 \\
BC5CDR full (6) & .974 & 1.26 & .962--.974 & 1.18--3.31 \\
WNUT full+LLM (7) & .753 & 7.13 & .670--.758 & 4.91--23.48 \\
\bottomrule
\end{tabular}
\caption{Leave-one-extractor-out stability on gold units. Ranges cover
the pools obtained by dropping each extractor in turn. Errors are in
percent.}
\label{tab:loo}
\end{table}

Retraining the transformers with four new seeds moves each extractor's
coverage by at most about 40 mentions on WNUT-17
(Table~\ref{tab:seeds}). Saturation stays at 0.74--0.77, Jackknife2 error
at 23.5--26.1\% for the six-system pool and 6.2--7.8\% with the LLM, and
audit error at 5.0--5.9\%. CoNLL-2003 is equally stable across two new
seeds and a DistilRoBERTa swap. Replacing the second WNUT-17 transformer
with a Twitter-pretrained checkpoint raises its coverage from 406 to 601
mentions and saturation to 0.84, yet Jackknife2 error rises to 27.2\%
while the audit stays at 5.0\%. A stronger in-domain extractor therefore
does not fix output-only estimation, and higher saturation does not
imply lower error.

Dropping any one extractor never changes the support regime
(Table~\ref{tab:loo}). Every high-support leave-one-out pool keeps
$\widehat{\mathcal S}>0.96$ and Jackknife2 error below 3.4\%, and every
WNUT-17 pool keeps $\widehat{\mathcal S}<0.76$ and error above 4.9\%.
Dropping the LLM returns WNUT-17 to the six-system error of 23.5\%.

\section{Reproducibility}

The statistical pipeline operates on cached extractor predictions. It
constructs gold capture matrices, forms predicted clusters, computes
population estimates, evaluates label-budget methods, runs simulations,
and generates tables and figures. This organization permits reproduction
of the statistical analyses without rerunning the underlying extractors.

Randomized label-budget methods use 1,000 Monte Carlo trials, bootstrap
analyses use 2,000 resamples, and synthetic experiments use 500
replications. All randomized analyses use seed 42. The archive contains
environment specifications, cached predictions, capture tables, aggregated
results, prompt configurations, and figure-generation scripts, and is
available at \url{https://github.com/Nischal1011/capture-recapture-ner}. The
complete pipeline can be run from the repository root with
\texttt{./runall.sh}. Representative commands are provided below. All
scripts are located in the \texttt{scripts/} directory.

\paragraph{Capture tables and population estimators}
{\footnotesize
\begin{verbatim}
python scripts/build_capture_tables.py \
  --dataset conll2003 \
  --data-file data/conll2003.pkl \
  --pred-dir outputs/conll2003 \
  --out-dir \
    analysis/conll2003_full_no_llm_6models \
  --scope intersection

python scripts/run_capture_recapture.py \
  --dataset conll2003 \
  --out-dir \
    analysis/conll2003_full_no_llm_6models
\end{verbatim}
}
These commands construct the capture tables and run the oracle population
estimators used in Table~\ref{tab:gold_results} of the main text and
Tables~\ref{tab:oracle-results}--\ref{tab:saturation-results}. Commands for all seven
evaluation settings are included in \texttt{runall.sh}.

\paragraph{Practical estimation baselines}
{\footnotesize
\begin{verbatim}
python scripts/baselines_comparison.py \
  --dataset conll2003 \
  --analysis-dir \
    analysis/conll2003_full_no_llm_6models \
  --data-file data/conll2003.pkl \
  --split test \
  --n-trials 1000
\end{verbatim}
}
This analysis evaluates agreement thresholds, cluster adjustment,
unassisted random sentence sampling, and prediction-powered residual
correction. It supports Table~\ref{tab:practical} of the main text and
Tables~\ref{tab:threshold-results}, \ref{tab:practical-results},
and~\ref{tab:false-positive-results}.

\paragraph{Structural-zero simulation}
{\footnotesize
\begin{verbatim}
python \
  scripts/simulation_zero_capture_mass.py \
  --out-dir analysis/simulation_final \
  --n-sim 500 \
  --n-entities 5000 \
  --m-systems 6 \
  --n-sentences 3000 \
  --max-rho 0.50 \
  --rho-step 0.05 \
  --ppi-budgets 25,50,100,200 \
  --seed 42
\end{verbatim}
}
This command reproduces the controlled structural-zero analysis reported in
Figure~\ref{fig:structural_zero_stress} of the main text,
Figures~\ref{fig:structural-zero-main} and~\ref{fig:ppi-label-efficiency},
and Table~\ref{tab:simulation-results}.

\paragraph{Jackknife2 bootstrap intervals}
{\footnotesize
\begin{verbatim}
python scripts/bootstrap_j2_ci.py \
  --n-boot 2000 \
  --seed 42
\end{verbatim}
}
This command computes the sentence-block bootstrap intervals reported in
Table~\ref{tab:oracle-results}.

\paragraph{Population-total and recall inference}
{\footnotesize
\begin{verbatim}
python scripts/recall_and_ci_analysis.py \
  --n-trials 1000 \
  --seed 42 \
  --budgets 25,50,100,200,500 \
  --save-proxy-audit
\end{verbatim}
}
This analysis jointly estimates the captured and total mention counts,
constructs logit-scale recall intervals, and evaluates the PPI++ sensitivity
variant. It reproduces
Tables~\ref{tab:design-inference}--\ref{tab:ppi-tuned}.

\paragraph{CoNLL++ robustness analysis}
{\footnotesize
\begin{verbatim}
pip install datasets
python scripts/cleanconll_rerun.py
\end{verbatim}
}
The script downloads the corrected CoNLL++ reference
\cite{wang2019crossweigh} from Hugging Face and reruns the oracle analysis
reported in Table~\ref{tab:conll-robustness}. Internet access is required only when downloading
the corrected reference.

\paragraph{Additional analyses}
{\footnotesize
\begin{verbatim}
python scripts/additional_analyses.py \
  --n-trials 2000 --seed 42
python scripts/cost_equivalence.py
python scripts/residual_by_stratum.py

python scripts/prepare_crossner.py
bash scripts/run_crossner.sh
bash scripts/run_crossner_low.sh
python scripts/crossner_eval.py
python scripts/crossner_eval.py \
  --suffix _low

bash scripts/run_seed_replicates.sh \
  wnut17 "1 2 3 4"
python scripts/seed_stability.py
\end{verbatim}
}
The first script produces the design, pilot-test, proxy-sensitivity,
saturation, and leave-one-out analyses
(Tables~\ref{tab:designs}, \ref{tab:proxy-sensitivity}--\ref{tab:pilot},
and~\ref{tab:loo}). The next two produce
Tables~\ref{tab:cost} and~\ref{tab:residual-strata}. The CrossNER scripts
download the corpus, train both pools, and produce
Table~\ref{tab:crossner-full}. The last two retrain the transformers with
new seeds and produce Table~\ref{tab:seeds}.

\paragraph{Figure generation}
{\footnotesize
\begin{verbatim}
mkdir -p figures

python scripts/make_theory_figures.py

python \
  scripts/make_regime_detection_fig.py \
  --out figures/regime_detection.pdf \
  --min-k 3

python scripts/make_dependence_heatmap.py

python scripts/make_ablation_figure.py \
  --preset full_best \
  --out \
figures/ablation_error_vs_k_full_best.pdf

python scripts/make_ablation_figure.py \
  --preset full_nonllm \
  --out \
figures/ablation_error_vs_k_full_nonllm.pdf

python scripts/make_ablation_figure.py \
  --preset llm500 \
  --out \
figures/ablation_error_vs_k_llm500.pdf

python scripts/make_frame_effect_figure.py
\end{verbatim}
}

\section{Limitations}

Extractor outputs cannot identify a true subpopulation that leaves no
nonzero capture history. Observable saturation and sensitivity to pool
composition can indicate weak support, but they cannot determine the
amount of structural missed mass. Representative labels or additional
assumptions remain necessary. Furthermore, the estimand is relative to the adopted benchmark reference, meaning benchmark-label incompleteness remains an unmeasured variable; while the CoNLL++ experiment mitigates this for CoNLL-2003, it does not substitute for an independently audited guideline standard. 

Predicted clusters introduce false positives, boundary errors, type
errors, and possible fragmentation. Agreement filtering and cluster
labels reduce these errors but cannot make predicted clusters
equivalent to oracle mention units. A blinded human-adjudication study comparing independently annotated sentences with the benchmark remains future work. The CoNLL++ analysis provides evidence of benchmark discrepancies, but it does not replace independent adjudication under a fixed annotation protocol.

The evaluation covers three corpora with seven extractor settings and
five CrossNER domains with ten pools. Singleton saturation transfers
across domains only at a loose tolerance and is distorted on predicted
clusters (Section~\ref{sec:pilot}), so it serves as a warning rather than
a decision rule. The pilot test needs more than 50 sentences to reject
output-only estimates with moderate error. The mentions missed by all evaluated extractors on WNUT-17 do not establish zero capture probability under every possible extractor. 

Jackknife2 performs best or ties for best in the evaluated oracle
settings but is not universally optimal under arbitrary dependence
and heterogeneity. Log-linear performance also depends on model
specification and selection.

Full-corpus LLM extraction is evaluated on WNUT-17. CoNLL and BC5CDR use
fixed 500-sentence LLM subsets because of inference cost. Conclusions
about adding an LLM on those corpora therefore apply to the evaluated
subsets. 

The equal-effort comparison counts span decisions rather than measured
annotation time. Adding a missed mention takes longer than verifying a
highlighted one, and a timed annotation study remains future work,
although additions are a minority of decisions and the comparison is
robust to weighting them more heavily (Section~\ref{sec:cost}). Finally, we note that recall confidence intervals can degenerate at very small budgets (e.g., $m=25$) on near-ceiling corpora where true variation approaches the boundary limit.

The synthetic experiment isolates structural missed mass under a
specified data-generating process. It establishes a controlled failure
mode and does not imply that any particular real corpus has the same
structural-zero fraction or residual distribution.

\end{document}